\documentclass[10pt,twocolumn,letterpaper]{article}
\usepackage[pagenumbers]{cvpr}
\usepackage{amsmath,amssymb}
\usepackage{booktabs,tabularx,multirow}
\usepackage{colortbl}
\usepackage{microtype}
\usepackage{graphicx}
\usepackage{bbm}
\usepackage{pifont}
\usepackage{fontawesome5}
\definecolor{linkmagenta}{HTML}{C2185B}

\definecolor{cvprblue}{rgb}{0.21,0.49,0.74}
\usepackage[pagebackref,breaklinks,colorlinks,allcolors=cvprblue]{hyperref}

\usepackage{tcolorbox}
\colorlet{findingblue}{cvprblue}
\colorlet{findingbg}{cvprblue!6}
\newtcolorbox{findingbox}{colback=findingbg,colframe=findingblue,boxrule=1.2pt,arc=2.5mm,left=5pt,right=5pt,top=3pt,bottom=3pt,before skip=6pt,after skip=6pt}
\newcounter{finding}
\newcommand{\finding}[1]{\refstepcounter{finding}\begin{findingbox}\textbf{Finding \thefinding}\\#1\end{findingbox}}
\definecolor{pivotblue}{HTML}{3998BA}
\newcommand{\NAME}{\textbf{\textcolor{pivotblue}{APRO}}}

\newcommand{\task}[1]{\textit{#1}}

\newif\ifshowcomments
\showcommentstrue

\newcommand{\modelhead}[2]{\shortstack{#1\\#2}}
\newcommand{\scci}[2]{\begin{tabular}[t]{@{}r@{}}#1\\[-2pt]{\color{gray}\scriptsize #2}\end{tabular}}

\def\confName{CVPR}
\def\confYear{2027}

\title{Measuring Agentic Physical Reasoning}

\author{\textbf{Heekyung Lee}\hspace{0.8em}\textbf{Zirui Wang}\hspace{0.8em}\textbf{Fiona Ryan}\hspace{0.8em}\textbf{David M. Chan}\hspace{0.8em}\textbf{Trevor Darrell}$^{\dagger}$\hspace{0.8em}\textbf{Yutong Bai}$^{\dagger}$\\
\\
UC Berkeley}
\begin{document}

\twocolumn[{
\renewcommand\twocolumn[1][]{#1}
\maketitle
\begin{center}
    \centering
    \noindent\includegraphics[width=\linewidth]{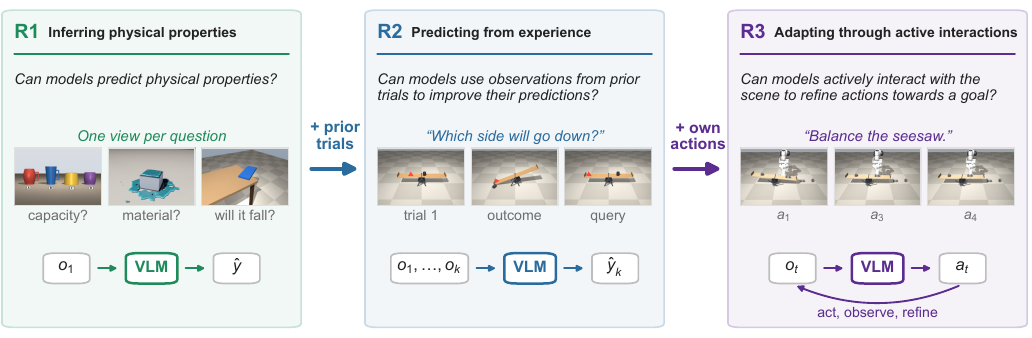}
    \captionof{figure}{\NAME{} evaluates VLMs on 3 regimes for agentic physical reasoning.}
    \label{fig:overview}
\end{center}
}]
{\renewcommand{\thefootnote}{\fnsymbol{footnote}}\footnotetext[2]{Corresponding authors.}}
\begin{abstract}
Recent vision-language models (VLMs) are emerging both as high-level planners and low-level executors for robotics.
Prior work has tackled benchmarking physical perception and end-to-end manipulation, but neither captures how physical perception translates into action.
We introduce \NAME{}, a unified simulator-grounded evaluation suite that evaluates agentic physical reasoning through three regimes: (1) Inferring physical properties, (2) Predicting from experience, and (3) Adapting through active physical interactions. \NAME{} contains 480 items across 11 tasks in controlled simulators, designed to reflect agentic physical reasoning. Evaluations on 4 proprietary and 2 open-weight VLMs reveal that models benefit from physical evidence in prediction, but they struggle to generate actions to acquire it.
\end{abstract}
\vspace{-\baselineskip}

\begin{center}
\begin{tabular}{lll}
{\raisebox{-0.2em}{\includegraphics[height=1.1em]{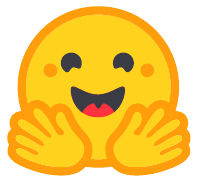}}} \href{https://huggingface.co/datasets/Kyunnilee/APRO}{\textbf{\textcolor{linkmagenta}{Data}}} &
{\faGithub} \href{https://github.com/Kyunnilee/apro}{\textbf{\textcolor{linkmagenta}{Code}}} &
{\faGlobe} \href{https://kyunnilee.github.io/blog/2026/apro/}{\textbf{\textcolor{linkmagenta}{Blog}}}
\end{tabular}
\end{center}

\section{Introduction}
Recent advances in vision-language models (VLMs) \citep{openai2026gpt6sol, anthropic2026claudeopus55, deepmind2026gemini4argon, deepmind2026gemini38flash, thinkingmachines2026inkling, qwen35blog, team2026kimi, zeng2026glm, xu2026deepseek, wu2024deepseek, tencent2026hy4, stepfun2026step5preview, qiao2026mimo, minimax2026m31flash, jhunjhunwala2026nemotron, meta2026musespark13} point toward a new paradigm in robot control. VLMs can serve as both high-level planners \citep{driess2023palm, shi2025hi} and low-level executors \citep{brohan2023rt, kim2024openvla, black2024pi_0}. In closed-loop control settings, these models choose and adjust actions based on feedback such as reaching a position or achieving a goal. Physical reasoning \citep{li2024phyre, tung2023physion, bakhtin2019phyre, sun2026triphysbench} plays an important role in this feedback loop, as physical properties of the scene often determine the outcome of actions. Consider a robot using a hammer to drive a nail. The hammer has tilted after an initial grasp. The robot can use this observation to reason about its mass distribution and adjust its grasp location to one that offers a stable pickup before swinging. This requires more than correcting an execution error; the model must infer physical properties from observations and use that understanding to guide subsequent actions.

Existing benchmarks evaluate these capabilities from two perspectives: physical understanding and action in agentic settings. Physical reasoning benchmarks, such as PhysBench~\cite{chow2025physbench} and PhysicsMind~\cite{mak2026physicsmind}, assess models using fixed observations, outside the action–feedback loop. These settings provide limited insight into whether models can revise their predictions with additional physical information or acquire that information through interaction. Meanwhile, robotic manipulation benchmarks, such as LIBERO~\cite{liu2023libero} and RoboLab~\cite{yang2026robolab}, emphasize task success without separately measuring the physical inferences and belief updates that contribute to it. Neither line of work can tell whether a failure comes from inferring physical properties, updating them with evidence, or acting on them.

With this motivation, we introduce \NAME{} (\textbf{A}gentic \textbf{P}hysical \textbf{R}easoning \textbf{O}lympiad), a unified simulator-grounded evaluation suite organized under three evaluation regimes (\cref{fig:overview}): (1) inferring physical properties, which asks whether models can predict physical properties and outcomes from partial observation; (2) predicting from experience, which asks whether they can use observations from prior trials to improve their predictions; and (3) adapting through active interactions, which asks whether they can actively interact with the scene to refine their actions towards a goal. \NAME{} contains 480 evaluation items across 11 tasks, where all three regimes share a common simulation setting that tests physical reasoning, action planning, and execution in agentic robotics. We further conduct an oracle analysis by providing ground-truth physical parameters from the simulator to examine whether model failures arise from missing physical information or an inability to reason with it. We publicly release the \NAME{} dataset, evaluation code, and model reasoning traces used in this paper for analysis.

We evaluate 6 VLMs, including 4 proprietary and 2 open-weight models, across the three evaluation regimes. We find that while models can reason and act effectively when provided with relevant physical evidence, they struggle to actively acquire such evidence through exploration. The key findings are:
\begin{itemize}
    \setlength{\itemsep}{0pt}
    \item Models effectively leverage additional evidence to improve their understanding of physical properties.
    \item Models utilize evidence from observed trials to improve predictions but struggle with more complex physical scenarios.
    \item Models struggle to generate informative actions that reveal unknown physical properties and guide subsequent decisions.
\end{itemize}
 
\section{Related Work}

\paragraph{Evaluations on physical understanding.}
Physical understanding evaluations assess whether models can infer physical properties and predict outcomes from observations.
CLEVRER \citep{yi2020clevrer} studies predictive reasoning about physical collision events, while ComPhy \citep{chen2022comphy} and Physion++ \citep{tung2023physion} examine the inference of latent physical properties from observed dynamics.
ContPhy \citep{zheng2024contphy} extends physical reasoning to continuum phenomena, and PhysBench \citep{chow2025physbench} evaluates broader physical understanding across object properties, scene relationships, and dynamics.
More recent evaluations, including PhysicsMind \citep{mak2026physicsmind}, QuantiPhy \citep{puyin2026quantiphy}, and TriPhysBench \citep{sun2026triphysbench}, investigate physical mechanics, quantitative estimation, and solving physics problems that require identifying relevant physical quantities and applying physical laws.
These evaluations establish the importance of physically grounded inference, including reasoning from multiple images. 
APRO extends this direction by examining how models \emph{gradually utilize additional physical evidence} and whether their physical understanding \emph{translates} into goal-directed actions.

\begin{figure*}[t]
    \centering
    \includegraphics[width=0.9\textwidth]{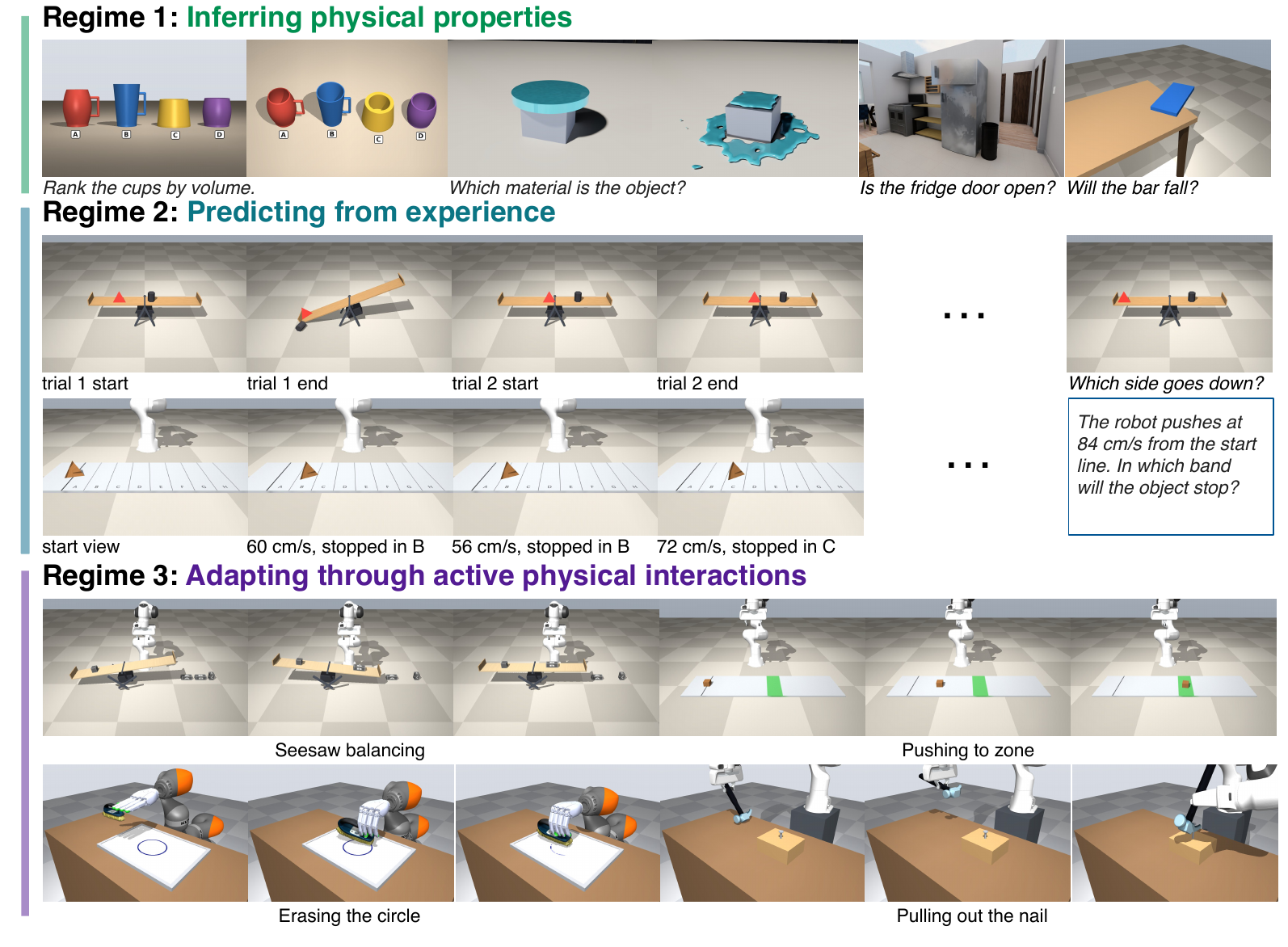}
    \caption{\NAME{} (Agentic Physical Reasoning Olympiad) consists of 11 tasks with 480 items.}
    \label{fig:dataset}
\end{figure*}

\paragraph{Evaluations on robotic manipulation.}
Robotic manipulation evaluations assess whether models can accomplish physical goals through robot control. 
RLBench \citep{james2020rlbench}, CALVIN \citep{mees2022calvin}, LIBERO \citep{liu2023libero}, ManiSkill \citep{mu2021maniskill}, and RoboCasa \citep{nasiriany2024robocasa} evaluate task completion, generalization, and long-horizon manipulation across diverse environments.
VLABench \citep{zhang2025vlabench} further emphasizes language-conditioned manipulation with complex reasoning requirements, while RoboLab \citep{yang2026robolab} investigates the robustness of generalist robot policies under controlled environmental perturbations.
Recent evaluations, including RoboCerebra \citep{han2026robocerebra} and LIBERO-Agent \citep{diao2026libero}, investigate the use of general-purpose vision-language models for robotic manipulation through hierarchical planning and closed-loop robot control.
On the other end, CodeActionBench \citep{lyu2026codeactionbench} and EmbodiedSWE \citep{shen2026embodiedswe} examine models that generate and refine executable robot-control code.
Although these evaluations characterize manipulation capabilities and execution failures, they do not systematically isolate the contribution of physical understanding to task performance. 
APRO complements these efforts by evaluating how \emph{explicit physical knowledge affects manipulation outcomes}. Through controlled access to ground-truth physical properties and different levels of action abstraction, we investigate whether failures arise from \emph{insufficient physical information} or \emph{difficulties translating that information} into successful actions.

\paragraph{Evaluations on interactive agents.}
Interactive agent evaluations assess whether agents can act, observe feedback, and adapt across multiple steps.
VisGym \citep{wang2026visgym} provides diverse visual-interaction environments for studying perception, reasoning, planning, and feedback utilization, while EmbodiedBench \citep{yang2025embodiedbench} and SpatialWorld \citep{gao2026spatialworld} evaluate multimodal agents across embodied and spatially grounded tasks.
More directly related to interactive \textit{physical} reasoning, PHYRE \citep{bakhtin2019phyre} and I-PHYRE \citep{li2024phyre} investigate physical puzzle solving and intervention planning, and IPR-1 \citep{zhang2026ipr} examines generalization of physical reasoning through interactive games.
CHAIN \citep{wu2026perception} evaluates action sequences constrained by physical structure, while PhysMent \citep{chan2026physment} studies active experimentation through simulator-mediated interactions.
Recent embodied evaluations, including RoboQuest \citep{renhang2026roboquest}, SpaceAct \citep{shi2026spaceact}, and Embodied Playground \citep{chen2026embodied}, further examine active information gathering, physically grounded execution, and feedback-driven adaptation.
\NAME{} builds on these directions with a complementary emphasis on the \emph{relationship} between physical inference, accumulated evidence, and active physical interaction. 
Our three regimes characterize how models infer physical properties, incorporate observations from prior trials, and use interaction feedback to pursue physical goals.

\section{Evaluating Agentic Physical Reasoning}
\label{sec:framework}

\subsection{Three Evaluation Regimes}
\label{subsec:regime_overview}

Let a scene be defined by state $s_t$ and physical parameters $\theta$, such as geometry, mass distribution, friction, and material properties. The model receives a high-level question or goal $q$ along with observations $o_t=R(s_t)$ generated by the simulator. When the model takes an action $a_t$, the simulator updates the scene and provides feedback:
\begin{equation}
s_{t+1}=F(s_t,a_t;\theta), \qquad z_{t+1}=V(s_t,a_t,s_{t+1}),
\end{equation}
where $s_{t+1}$ is the updated scene state and $z_{t+1}$ represents feedback, such as a settled angle or execution error. The evaluator retains a privileged state for scoring from the simulator parameters, while the model receives only observations and fields specified by its evaluation regime. This lets us control information access and opportunities for interaction, and examine how each affects model performance.

\paragraph{Regime 1: Inferring Physical Properties.}
\textit{Can models predict physical properties?} Regime 1 is the basic prediction baseline where the model predicts $\hat y=f(o,q)$. The model does not receive additional observations or feedback during inference. We test the models on tasks of physical perception, prediction of dynamics, and inferring hidden quantities. Because scenes are simulated, we restrict Regime 1 to properties determinable from the observation (e.g., height, shape, state).

\paragraph{Regime 2: Predicting from Experience.}
\textit{Can models use observations from prior trials to improve their predictions?} This regime evaluates whether models can use additional observations (e.g., the rollout result of a seesaw under a different setting) to improve their physical reasoning. For each scene $i$, we progressively provide observations derived from prior trials, such as observed outcomes under different physical settings. These observations provide partial information about hidden physical properties without directly revealing the correct answer. At each stage $k$, the model uses the accumulated observations $c_i^{(k)}$ to generate a prediction.
\begin{equation}
    \hat{y}_i^{(k)} = f(o_i, q_i, c_i^{(k)}),
    \qquad k = 0, \ldots, K,
\end{equation}
where $o_i$ is the initial observation, $q_i$ is the question, and $c_i^{(k)}$ represents the cumulative observations provided up to stage $k$, with $c_i^{(0)} = \emptyset$. We evaluate how effectively models use these observations to infer physical properties and improve their predictions as more evidence becomes available.

\paragraph{Regime 3: Adapting through Active Interactions.}
\textit{Can models actively interact with the scene to refine actions towards a goal?} Regime 3 evaluates whether models can improve their physical understanding and actions through trial and error. At each step $t$, the model selects an action
\begin{equation}
    a_t = \pi(q, h_t),
\end{equation}
where $q$ is the task goal and $h_t$ contains the history of observations, actions, and their outcomes. After executing the action, the model receives a new observation $o_{t+1}$ and feedback $z_{t+1}$, which it can use to refine subsequent actions. Each interaction can both advance the task and reveal hidden physical properties, but incurs an exploration cost. We evaluate active physical reasoning in two complementary settings:
\begin{enumerate}
    \item \textbf{Physical Principle Discovery (Knowledge Acquisition):}
    Models explore the environment to infer hidden physical properties and use the acquired knowledge to solve the task. For example, in the seesaw balancing task, models have to test different objects on different placements, understand properties from the outcomes, and generate actions to achieve the goal.
     \item \textbf{Tool Manipulation (Knowledge and Skill Acquisition):} Models must infer physical properties and refine their actions through repeated attempts, as poor grasps or sub-actions can lead to task failure. For example, when hammering a nail, a model must adjust its grasp if the initial configuration fails to support effective hammering. 
\end{enumerate}

\subsection{Diagnosing Physical Reasoning with Oracle Information}
\label{subsec:evidence}
In Regimes 1 and 3, we additionally evaluate models at different levels of access to oracle physical information from the simulator state. This tests their ability to reason about explicit physical properties. We manually organize fine-grained physical information into semantically meaningful \emph{evidence categories}, grouping parameters according to the physical entities or actions they describe. For example, evidence may be grouped into object-specific properties (e.g., box mass, geometry), mechanism-specific properties (e.g., friction), and action-specific parameters (e.g., applied force and direction). For each benchmark item, we reveal these groups of information progressively along with the item's fixed prompt, evaluating the models at each evidence condition to measure how different amounts of information acquisition affect prediction accuracy. In this setting, each condition is evaluated through an independent request without retaining previous model responses. Therefore, we analyze the model predictions focusing on the changes in predictions across paired evidence additions. We provide details on the task-specific evidence conditions in \cref{sec:supp_evidence}.

\section{Dataset and Experimental Details}
\label{sec:benchmark}
\subsection{Dataset Details}
We construct \NAME{}, a dataset designed to measure agentic physical reasoning in VLMs across the three evaluation regimes. 
It has 480 items across 11 tasks with 4--5 oracle evidence steps per R1 task for diagnosis and spans 3 simulation engines \citep{todorov2012mujoco, nvidia2026isaacsim, li2024behavior}. Table~\ref{tab:tasks} lists the tasks, and Figure~\ref{fig:dataset} shows examples; further qualitative examples are in \cref{sec:supp_examples}.

\begin{table}[t]
\centering\footnotesize
\setlength{\tabcolsep}{3.5pt}
\caption{\textbf{Task taxonomy.} R1: inferring physical properties; R2: predicting from experience; R3: adapting through active interactions.}
\label{tab:tasks}
\sbox0{\begin{tabular}{@{}llrll@{}}
\toprule
ID & Task & Items & Simulator & Output \\
\midrule
\multicolumn{5}{@{}l}{\textit{R1: Inferring physical properties}} \\
R1-1 & Cup capacity & 50 & MuJoCo & Ranking \\
R1-2 & Material type & 50 & Isaac Sim & Multiple choice (4) \\
R1-3 & Visible object state & 50 & OmniGibson & Open / Closed \\
R1-4 & Stability & 50 & MuJoCo & Fall / Stay \\
\midrule
\multicolumn{5}{@{}l}{\textit{R2: Predicting from experience}} \\
R2-1 & Seesaw prediction & 50 & MuJoCo & L / R / B \\
R2-2 & Plinko & 50 & MuJoCo & Entrance match \\
R2-3 & Push prediction & 50 & MuJoCo & Stop band (A-H) \\
\midrule
\multicolumn{5}{@{}l}{\textit{R3: Adapting through active interactions}} \\
R3-1 & Seesaw balancing & 50 & MuJoCo & Text (box, location) \\
R3-2 & Box pushing & 50 & MuJoCo & Text (push speed) \\
R3-3 & Tool manip.: low level & 10, 10 & MuJoCo & Code (API) \\
R3-4 & Tool manip.: high level & 10 & MuJoCo & Code (API) \\
\bottomrule
\end{tabular}}%
\ifdim\wd0>\linewidth\resizebox{\linewidth}{!}{\usebox0}\else\usebox0\fi
\end{table}

\paragraph{Inferring physical properties (R1).}
We evaluate whether VLMs can recognize and infer basic physical properties of objects from a partial observation, without any previous example. These properties include object geometry, capacity, material type, visible physical states, and stability, which can be determined from the available observations. In detail, we test whether models can \task{R1-1}: rank cups by how much water they can hold, \task{R1-2}: identify an object's material from its state before and after a simulated event, \task{R1-3}: recognize whether an object's door or drawer is open or closed, and \task{R1-4}: predict whether an object placed near a table edge will fall or stay.

\paragraph{Predicting from experience (R2).}
We evaluate whether VLMs can reason about physical dynamics in order to predict an outcome in simulation when the outcomes of a set of earlier trials in the same setup are given. Specifically, we test whether models can \task{R2-1}: predict which side of a seesaw will go down, given earlier trial runs, \task{R2-2}: predict which bin a ball will land in for each entrance of a Plinko board, given the trajectories of earlier drops, and \task{R2-3}: predict where a pushed object will stop at a new push speed, given earlier pushes at other speeds. These tasks require reasoning about hidden properties from previously given observations to make a good prediction or refine a previous prediction.

\paragraph{Adapting through active interactions (R3).}
We evaluate whether VLMs can interact with physical environments, learn from the outcome, and iteratively refine their actions to achieve a high-level goal. We study this in two settings:

\textbf{(1) Physical Principle Discovery (R3).}
We design \textit{Balance the Seesaw} and \textit{Push the Box} from Regime 2 in an interactive setting. Regime 3 evaluates whether models can discover hidden physical properties through interaction and use this knowledge to achieve a goal. In \textit{Balance the Seesaw}, the model must balance $k$ given objects with unknown physical properties, such as mass, by testing different placements and observing the outcomes. In \textit{Push the Box}, the model applies forces to an object, observes its displacement, and adjusts subsequent actions to reach a target region. Both tasks require models to learn from previous trials and improve their decisions. In these tasks, low-level robot control is handled through inverse kinematics so that the evaluation is focused on the ability to plan physical interventions rather than executing individual robot movements.

\textbf{(2) Tool Manipulation (R3).}
We evaluate whether models can refine manipulation actions using feedback to accomplish high-level goals through tool manipulation tasks. For example, when instructed to hammer a nail, a model must generate an initial grasp and observe the resulting hammer pose. If the hammer is tilted, the model can adjust its grasp location or hand configuration before attempting to hammer the nail. Thus, this setting tests the model's end-to-end ability to plan actions, execute them, and adapt based on their outcomes to achieve a manipulation goal.

Each task provides a one-sentence instruction and partial observations of a simulated scene. Models interact with the environment by generating Python code through a provided robot API. They can decide when to observe, where to grasp, and how to refine their actions based on feedback. This setting evaluates whether models can adapt their manipulation strategies to achieve a high-level goal.

We evaluate 10 tool-manipulation tasks across two robot embodiments: a five-fingered Sharpa hand mounted on a KUKA iiwa arm and a Franka Panda with a parallel-jaw gripper. To examine the effect of control abstraction, we evaluate the Sharpa hand under two interfaces: low-level joint-position control and high-level skill commands specifying actions and target locations. More details about the data setup and robot APIs are in \cref{sec:supp_setup}.

\subsection{Evaluation Details}
\paragraph{Models}
We evaluate 6 vision-language models (VLMs), including four proprietary models, i.e., Gemini 4 Argon \citep{deepmind2026gemini4argon}, GPT-6 Sol \citep{openai2026gpt6sol}, Gemini 3.8 Flash \citep{deepmind2026gemini38flash}, and Claude Opus 5.5 \citep{anthropic2026claudeopus55}, and two open-weight models, i.e., Qwen3.5-27B \citep{qwen35blog} and Qwen3.5-9B \citep{qwen35blog} for Regime 1 and Regime 2 tasks. For active interactions (Regime 3), we evaluate two proprietary and two open-weight models in principle discovery, and five models in tool manipulation.

\paragraph{Oracle settings for diagnosis.}
We provide 4--5 evidence conditions for each R1 task and report the fine-grained results in \cref{fig:supp_r1_ladder}. We progressively add one category of ground-truth evidence from the simulator state starting from no evidence. For R3 tasks, we also have oracle settings for analysis (one additional block of properties of the objects involved in the interaction).

\begin{table*}[t]
\centering\small\setlength{\tabcolsep}{4.5pt}
\caption{\textbf{Results for R1 and R2 tasks (\%).} LLM-as-a-judge scores for Regime 1 and Regime 2 tasks. 95\% bootstrap intervals and exact-match results are in Appendix \cref{tab:supp_ci}. Random: expected score of a uniform guess (over the answer options). Majority: always the most frequent answer (multiple-choice and yes/no tasks only). }
\label{tab:baseline}
\begin{tabular}{ll*{6}{r}rr}
\toprule
& & \multicolumn{4}{c}{Proprietary Models} & \multicolumn{2}{c}{Open-weight Models} & \multicolumn{2}{c}{Baselines}\\
\cmidrule(lr){3-6}\cmidrule(lr){7-8}\cmidrule(lr){9-10}
ID & Task & \modelhead{GPT-6}{Sol} & \modelhead{Gemini 4}{Argon} & \modelhead{Gemini 3.8}{Flash} & \modelhead{Claude}{Opus 5.5} & \modelhead{Qwen3.5}{27B} & \modelhead{Qwen3.5}{9B} & Random & Majority\\
\midrule

R1-1 & Cup capacity
& 40.0 & \underline{48.0} & 34.0 & \textbf{50.0} & 24.0 & 30.0 & 21.0 & -- \\
R1-2 & Material type
& 50.0 & 56.0 & \textbf{62.0} & \underline{58.0} & 28.0 & 32.0 & 25.0 & 28.0 \\
R1-3 & Visible object state
& 54.0 & 52.0 & \underline{56.0} & \textbf{60.0} & 50.0 & 54.0 & 50.0 & 72.0 \\
R1-4 & Stability
& \textbf{70.0} & 54.0 & 56.0 & 56.0 & \underline{58.0} & 48.0 & 50.0 & 50.0 \\
\midrule
R2-1 & Seesaw prediction
& \textbf{64.0} & \underline{56.0} & 52.0 & \underline{56.0} & 52.0 & 50.0 & 33.3 & 34.0 \\
R2-2 & Plinko
& \textbf{64.1} & \underline{52.1} & 39.8 & 46.6 & 29.9 & 24.6 & 19.1 & -- \\
R2-3 & Push prediction
& \underline{70.0} & \textbf{72.0} & \textbf{72.0} & 56.0 & \underline{70.0} & 34.0 & 12.5 & 24.0 \\
\bottomrule

\end{tabular}
\end{table*}

\section{Results}
\label{sec:results}
\subsection{R1 Results: Inferring physical properties}
\label{sec:r1_results}
Table~\ref{tab:baseline} shows that proprietary models generally outperform open-weight models, with different strengths across tasks. Qwen3.5-9B and 27B achieve similar performance, where larger model size does not necessarily improve performance. Notably, all models struggle with recognizing open/closed object states, which requires reasoning about unmeasurable visual physical cues such as locating shadows and inferring object orientation from subtle visual cues.

\paragraph{Models can leverage evidence to improve their estimates.} Table~\ref{tab:r1_evidence} shows that models improve when evidence is given (oracle setting). Mean accuracy across all models improves from 49.2\% to 63.1\% (+13.9 points).

\begin{figure}[t]
    \centering
    \includegraphics[width=\columnwidth]{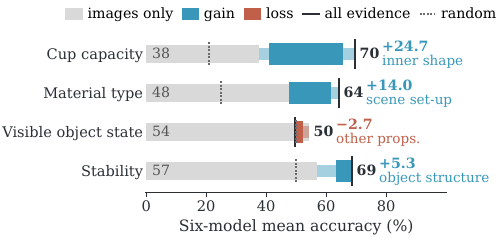}
    \caption{\textbf{Which evidence is critical for each task?} Mean accuracy across all models with images only (grey), then the change at each evidence step (blue: gain, red: loss; the largest gain is shown). Dotted: random baseline.}
    \label{fig:r1_waterfall}
\end{figure}

Gradually introducing evidence in groups led to progressive performance improvements. On cup capacity (\cref{fig:r1_cup_line}), the model mean increases from 37.7\% to 69.7\% as evidence accumulates. Models could integrate multiple pieces of partial evidence to progressively refine their physical estimates. Figure~\ref{fig:r1_waterfall} shows which evidence gives the largest gain on each task; per-step results for each model are in \cref{fig:supp_r1_ladder}.

\finding{Models know how to use evidence to improve physical perception. Revealing one important property can raise accuracy by 20 points, while irrelevant information has little negative impact.}

\begin{table}[t]
\centering\footnotesize
\setlength{\tabcolsep}{3pt}
\caption{\textbf{R1 accuracy (\%) with images only $\to$ with all evidence.} Darker, larger gain.}
\label{tab:r1_evidence}
\resizebox{\columnwidth}{!}{%
\begin{tabular}{lccccr}
\toprule
Model & \modelhead{Cup}{capacity} & Material & \modelhead{Visible}{state} & Stability & Gain \\
\midrule
GPT-6 Sol & \cellcolor{pivotblue!50}40$\to$82 & \cellcolor{pivotblue!34}50$\to$74 & \cellcolor{red!18}54$\to$46 & \cellcolor{pivotblue!24}70$\to$84 & \cellcolor{pivotblue!28}+18.0 \\
Gemini 4 Argon & \cellcolor{pivotblue!34}48$\to$72 & \cellcolor{pivotblue!24}56$\to$70 & \cellcolor{red!12}52$\to$50 & \cellcolor{pivotblue!28}54$\to$72 & \cellcolor{pivotblue!24}+13.5 \\
Gemini 3.8 Flash & \cellcolor{pivotblue!40}34$\to$64 & \cellcolor{pivotblue!12}62$\to$64 & \cellcolor{red!14}56$\to$52 & \cellcolor{pivotblue!22}56$\to$68 & \cellcolor{pivotblue!20}+10.0 \\
Claude Opus 5.5 & \cellcolor{pivotblue!44}50$\to$84 & \cellcolor{pivotblue!22}58$\to$70 & \cellcolor{red!18}60$\to$52 & \cellcolor{pivotblue!34}56$\to$80 & \cellcolor{pivotblue!26}+15.5 \\
Qwen3.5-27B & \cellcolor{pivotblue!48}24$\to$62 & \cellcolor{pivotblue!36}28$\to$54 & \cellcolor{pivotblue!14}50$\to$54 & \cellcolor{red!18}58$\to$50 & \cellcolor{pivotblue!25}+15.0 \\
Qwen3.5-9B & \cellcolor{pivotblue!34}30$\to$54 & \cellcolor{pivotblue!32}32$\to$54 & \cellcolor{red!20}54$\to$44 & \cellcolor{pivotblue!20}48$\to$58 & \cellcolor{pivotblue!22}+11.5 \\
\midrule
\textbf{Mean} & \cellcolor{pivotblue!40}37.7$\to$69.7 & \cellcolor{pivotblue!26}47.7$\to$64.3 & \cellcolor{red!15}54.3$\to$49.7 & \cellcolor{pivotblue!22}57.0$\to$68.7 & \cellcolor{pivotblue!24}+13.9 \\
\bottomrule
\end{tabular}}
\end{table}

\subsection{R2 Results: Predicting from experience}
\label{sec:regime2_results}

\begin{figure}[t]
    \centering
    \includegraphics[width=\columnwidth]{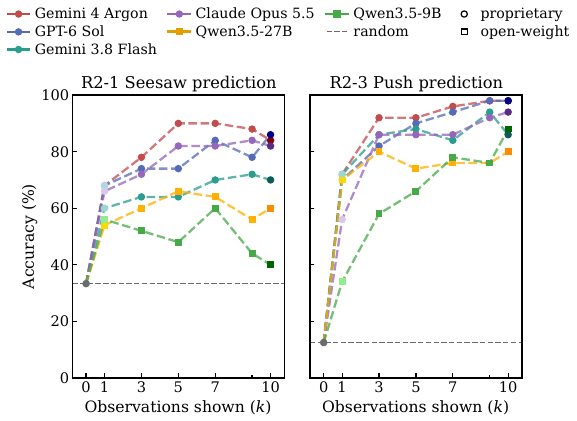}
    \caption{\textbf{Performance of Regime 2 tasks}: Accuracy given $k$ earlier trials on seesaw and push prediction.}
    \label{fig:r2_trials}
    \vspace{-1em}
\end{figure}

We report the performance of each model given $k$ prior trial observations in Figure~\ref{fig:r2_trials}. On push, the simpler task, the first two trials bring the largest gain. Every model, including both open-weight Qwen models, reaches at least 80\% with enough trials. On seesaw, more trials do not always help. Appendix \cref{tab:supp_ex_r2} shows examples.

\finding{Providing more trials helps on simple tasks but not always on complex tasks. On the push task, all models reach peak accuracy (90\%) given enough trials. For the seesaw task, providing additional trials does not always improve performance, as models get confused in their decisions.}

\begin{figure*}[t]
    \centering
    \includegraphics[width=\textwidth]{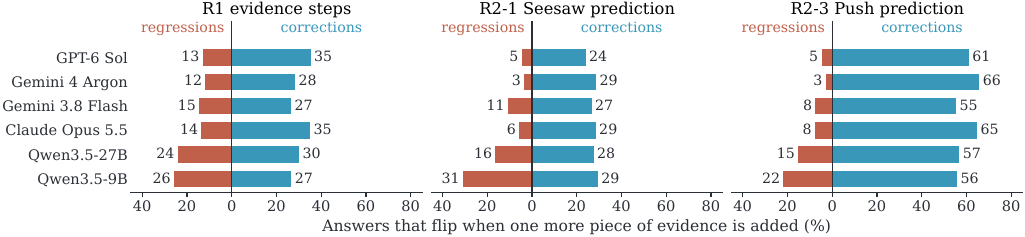}
    \caption{\textbf{Models differ in how well they retain correct answers.} Corrections (wrong$\to$right) and regressions (right$\to$wrong) (one more evidence step in R1, one more prior trial in R2), pooled over all consecutive pairs. Correction rates are similar across models; open-weight models regress far more often.}
    \label{fig:flips}
    \vspace{-1em}
\end{figure*}

\paragraph{Models differ in retaining their correct answers.}
Figure~\ref{fig:flips} shows, for every pair of consecutive conditions, the share of wrong answers that become right (Corrections) and of right answers that become wrong (Regressions). Corrections are common for all models given more information, but open-weight models are less stable. In R2, they turn right answers wrong in 15--31\% of cases, against at most 11\% for proprietary models. On seesaw, Qwen3.5-9B loses more correct answers than it gains, showing unstable predictions in complex tasks.

\finding{What differs among models is how well they can retain their correct answers. All models improve performance given more observations, yet open-weight models are less stable in keeping their correct answers.}

\subsection{R3 Results: Adapting through active interactions}
\label{sec:regime3_results}

We evaluate Regime 3 in two settings: (1) Physical Principle Discovery, where models must learn from repeated attempts to achieve a goal, and (2) Tool Manipulation, where models must observe the results of their actions and adjust their movements to complete a task.

\subsubsection{Physical Principle Discovery}

\finding{Models can leverage given physical evidence to improve actions to achieve a goal. Yet how well they can improve differs greatly across models.}

\finding{Models struggle to generate informative actions when they need to acquire physical evidence on their own. Without physical evidence, they struggle to achieve the high-level goal.}

\noindent There are two tasks: balance the seesaw with unfamiliar boxes, and push the box to the desired region.
We find that models struggle to generate information-seeking actions. In oracle settings, most models leverage the provided evidence to solve most scenes within 10 trials. Without this evidence, however, their success is limited, suggesting that models are more capable of reasoning with available information than generating informative actions to acquire it.

\begin{figure}[h]
    \centering
    \includegraphics[width=1.0\linewidth]{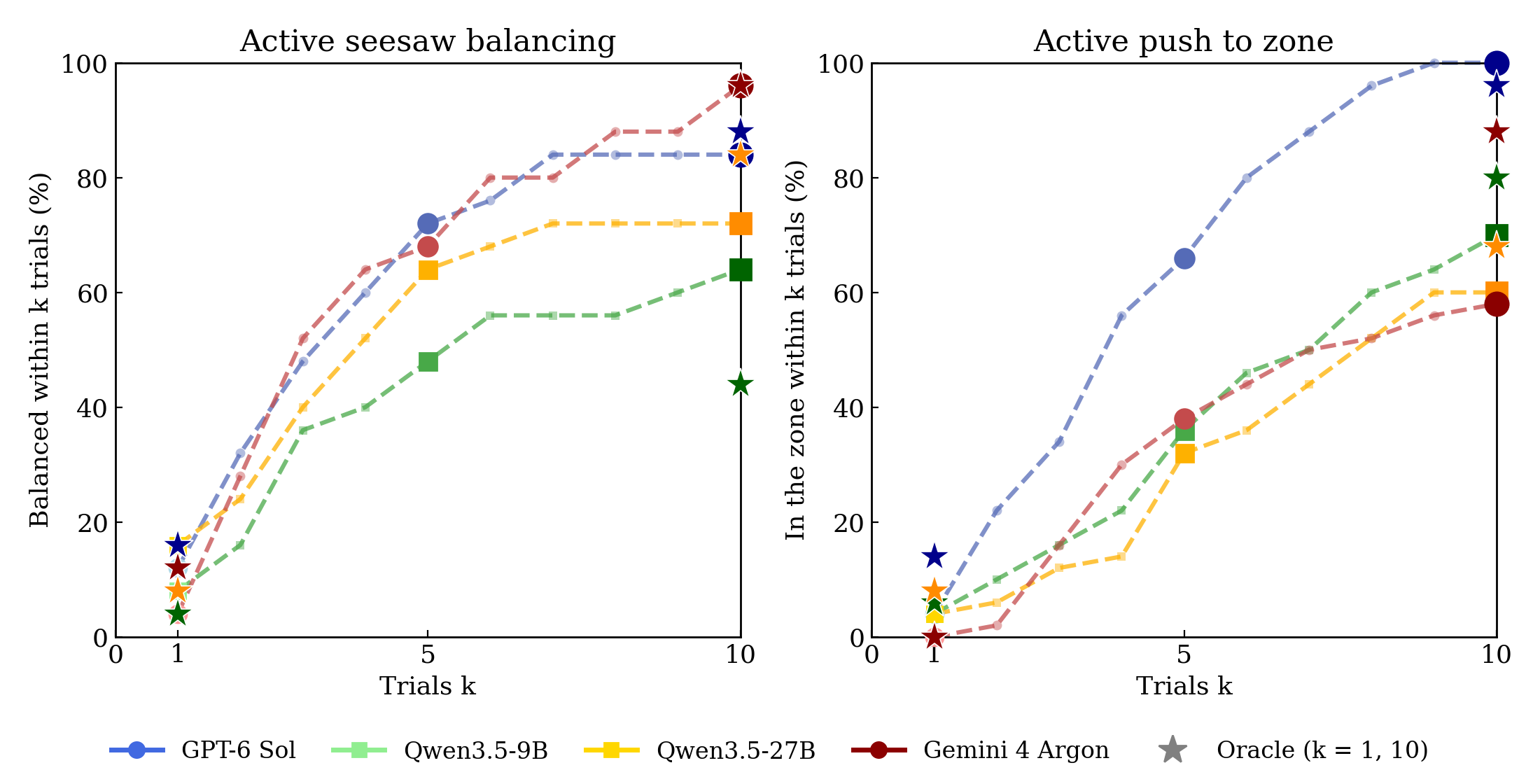}
    \caption{\textbf{Performance of Regime 3.} Success rate within $k$ trials on the seesaw and push tasks. Stars: oracle performance, with the evidence needed to solve the task given.}
    \label{fig:regime3_successrate}
\end{figure}

\paragraph{The benefit of interaction differs across tasks.}
Fig.~\ref{fig:regime3_successrate} shows how model success rates change over 1 to 10 trials. In the seesaw task (left), all models improve with more trials, with Gemini 4 Argon achieving the highest success rate (96\%) within ten trials. In contrast, in the active pushing task (right), GPT-6 Sol achieves 100\% success, while the other models reach only 58--70\%.

To understand Argon's performance difference between the two tasks, we examined how often models restart after overshooting the target in the pushing task. Gemini 4 Argon restarts only 3 times, compared to 31--40 times for the other models. We attribute this to qualitative observations that Gemini 4 Argon chooses conservative actions, often pushing gently compared to other models to reach the target within the trial budget. These results show that effective interaction requires not only using feedback from prior actions, but also taking actions that make sufficient progress toward the goal.

\paragraph{Physical evidence improves action efficiency.}
We further examine whether providing physical evidence explicitly helps models refine their actions more effectively during interaction. 
Fig.~\ref{fig:regime3_successrate} shows that additional evidence improves success rates for most models, while Qwen3.5-9B is the only model whose performance drops on seesaw with it.

The pushing task with additional physical evidence shows the clearest separation between open-weight and closed models. With evidence, Gemini 4 Argon's success rate increases from 58\% to 88\% within ten trials, where providing physical evidence helps overcome its conservative behavior. This highlights a difference in how effectively proprietary and open-weight models can use physical evidence to guide closed-loop actions.

\subsubsection{Tool Manipulation}

\paragraph{Low-level control is a major bottleneck.}
Table~\ref{tab:tools} shows large performance gaps across control interfaces on the same tasks. With high-level skills, Argon and Opus succeed on 8/10 tasks, compared to 6/10 and 4/10 with Sharpa joint control. Sol shows an even larger gap (6/10 vs.\ 0/10), suggesting that models can plan actions but struggle to execute them. In contrast, Qwen3.5-27B fails even with skills (1/10), often ending tasks without checking the outcome.

\finding{Additional physical evidence is not beneficial when low-level execution is the bottleneck. Models do reason about it in their traces, yet do not know how to use the evidence in control.}

\paragraph{Additional physical knowledge does not consistently improve execution.}
Providing ground-truth physical properties does not consistently improve success. With skills, Argon improves from 8 to 9 successes, while Opus drops from 8 to 7 and Sol from 6 to 4. In the reasoning traces, models mention the given properties but rarely use them in their executed code. Also, explicitly giving sub-action instructions to follow brought no consistent improvement. These results suggest that failures come mainly from execution difficulties rather than missing physical knowledge or task instructions.

\paragraph{Observing feedback does not guarantee better actions.}
Models can use feedback to correct their actions, but often fail to make effective adjustments. For example, Argon observes a tilted hammer, corrects its grasp, and succeeds. Sol instead adjusts the hammer's direction without fixing the grasp and eventually drops it. Across episodes, only 15--26\% of attempts following a failure make progress. This suggests that models can observe failures but struggle to turn feedback into better actions.

\begin{table}[t]
\centering\small\setlength{\tabcolsep}{3.2pt}
\caption{\textbf{Tool-use task completion.} Tasks completed out of 10 per robot and control interface.}
\label{tab:tools}
\sbox0{\begin{tabular}{llccccc}
\toprule
Robot & Harness & \modelhead{Gemini 4}{Argon} & \modelhead{GPT-6}{Sol} & \modelhead{Qwen3.5}{27B} & \modelhead{Qwen3.5}{9B} & \modelhead{Claude}{Opus 5.5}\\
\midrule
\multirow{2}{*}{Sharpa} & Joints & \textbf{6/10} & 0/10 & 0/10 & 0/10 & 4/10 \\
 & Skills & \textbf{8/10} & 6/10 & 1/10 & 0/10 & \textbf{8/10} \\
\midrule
Franka & Joints & 5/10 & 4/10 & 0/10 & 0/10 & \textbf{6/10} \\
\bottomrule
\end{tabular}}%
\ifdim\wd0>\linewidth\resizebox{\linewidth}{!}{\usebox0}\else\usebox0\fi

\end{table}

\paragraph{Qualitative Results.}
We analyze recorded rollouts from ten tool-manipulation tasks to better understand how models interact with the environment to control in real-world scenarios. Appendix \cref{fig:supp_ro_sharpa,fig:supp_ro_franka,fig:supp_ro_skills} show recorded successful and failed attempts. These examples illustrate how models use feedback to adjust their actions, and why some adjustments fail to improve task performance. We provide the full recorded rollouts and further analysis of model behaviors and failure cases in the Appendix.

\paragraph{Limitations.}
Our benchmark is evaluated only in simulation, so its results may not fully transfer to real robots. Most tasks have a limited number of evaluation items, and our tool-manipulation experiments cover only ten tasks. Future work should expand the tasks and models and evaluate physical reasoning on real robots.

\section{Conclusion}
We introduced \NAME{}, a simulator-grounded benchmark that evaluates agentic physical reasoning across three regimes: inferring physical properties, predicting from experience, and adapting through active interactions. Across the evaluated VLMs, we find that models use physical evidence when it is given, but struggle to explore to acquire it. Our findings highlight the importance of evaluating distinct stages of physical reasoning beyond overall task success rates. We believe this helps us better understand where models fail and how effectively they improve their predictions and actions in a closed loop.

\section*{LLM Usage Statement}
We used LLMs (Claude and GPT) to improve the clarity, grammar, and presentation of this paper, as well as to assist with code implementation, debugging, and experimental analysis. All research ideas, benchmark designs, and experimental decisions were developed by the authors. The authors carefully reviewed and verified all LLM-assisted content, including code and experimental results, and take full responsibility for the accuracy and integrity of this work.

\section*{Acknowledgement}
We thank Tsung-Han (Patrick) Wu, Ahmet Berke Gökmen for their invaluable feedback during the discussions.
Authors, as part of their affiliation with UC Berkeley, were supported in part by the National Science Foundation, US Department of Defense, and/or the Berkeley Artificial Intelligence Research (BAIR) industrial alliance program.

\clearpage

{\small\bibliographystyle{ieeenat_fullname}\bibliography{main}}
\clearpage
\setcounter{page}{1}
\appendix
\twocolumn[{
    \begin{center}
        {\LARGE\bfseries Measuring Agentic Physical Reasoning\par}
        \vspace{0.5em}
        {\LARGE Supplementary Material\par}
    \end{center}
    \vspace{1.5em}
}]

This supplement gives experimental details (\cref{sec:supp_exp}), dataset details (\cref{sec:supp_data}), and additional results (\cref{sec:supp_results}).

\section{Experimental Details}
\label{sec:supp_exp}
This section covers model and inference settings (\cref{sec:supp_models}), API cost (\cref{sec:supp_cost}), and prompts (\cref{sec:supp_prompts}).

\subsection{Models and Inference Settings}
\label{sec:supp_models}
Proprietary models (GPT-6 Sol, Gemini 4 Argon, Gemini 3.8 Flash, and Claude Opus 5.5) run through the OpenRouter API; open-weight models (Qwen3.5-27B, Qwen3.5-9B, and DeepSeek-VL2) are served locally with vLLM. Qwen3.5 runs in thinking mode with its model-card sampling: temperature $1.0$, top-$p$ $0.95$, top-$k$ $20$, min-$p$ $0$, presence penalty $1.5$, repetition penalty $1.0$, max tokens $32{,}768$. 

For R1 and R2, Gemini 2.5 Flash serves as a text-only LLM judge, so answers need not match the reply format exactly; exact-match scores are in \cref{sec:supp_ci}.

\subsection{API Cost}
\label{sec:supp_cost}
\cref{tab:supp_cost} reports the average API cost per item.

\begin{table}[h]
\centering\footnotesize
\setlength{\tabcolsep}{5pt}
\caption{\textbf{API cost per item.} R1/R2: one request (US cents); R3: one episode (US dollars).}
\label{tab:supp_cost}
\begin{tabular}{lrrrr}
\toprule
Task & Sol & Argon & Flash & Opus\\
\midrule
R1-1 Capacity  & 1.1 & 0.8 & 1.6 & 2.7 \\
R1-2 Material  & 0.9 & 0.7 & 0.7 & 1.9 \\
R1-3 State     & 0.4 & 0.3 & 0.2 & 0.8 \\
R1-4 Stability & 0.8 & 0.6 & 1.2 & 1.9 \\
\midrule
R2-1 Seesaw    & 3.8 & 2.9 & 2.5 & 7.3 \\
R2-2 Plinko    & 2.6 & 0.5 & 2.8 & 3.5 \\
R2-3 Push      & 2.1 & 1.8 & 1.5 & 4.5 \\
\midrule
R3-1 Seesaw    & \$0.04 & \$0.02 & -- & -- \\
R3-2 Push      & \$0.02 & \$0.03 & -- & -- \\
R3-3 Sharpa    & \$0.70 & \$2.44 & -- & \$8.77 \\
R3-3 Franka    & \$0.55 & \$0.40 & -- & \$0.94 \\
R3-4 Skills    & \$0.15 & \$0.22 & -- & \$0.33 \\
\bottomrule
\end{tabular}
\end{table}

\raggedbottom
\subsection{Prompts}
\label{sec:supp_prompts}
\newcommand{\promptbox}[2]{\par\addvspace{2pt}\noindent\fbox{\begin{minipage}{\dimexpr\columnwidth-2\fboxsep-2\fboxrule\relax}\scriptsize\raggedright\textbf{#1}\\[1pt]\ttfamily #2\end{minipage}}\par\addvspace{2pt}}
We provide all prompts used in evaluation and the prompt for the LLM judge.
First, we provide exact prompts of \NAME{} data. The main prompt is in black; oracle evidence is in grey.
\promptbox{R1-1 Cup Capacity, evidence step 2 (side and oblique views)}{%
\textcolor{gray}{State from the simulator (MuJoCo):\\
{[}outer shape{]}\\
outer\_height: A: 14.6 cm, B: 16.02 cm\\
outer\_rim\_diameter: A: 7.87 cm, B: 9.63 cm\\
outer\_bottom\_diameter: A: 7.87 cm, B: 6.96 cm}\\
The cups are labeled A, B from the left. Arrange the cups in order of how much water they can hold, from the most to the least. Reply with JSON only: \{"ranking": ["<letter>", "<letter>"]\}}
\promptbox{R2-1 Seesaw, $k=1$}{%
Trial runs (the same two objects on the same seesaw, other start positions; each is held level, then let go):\\
Image 1: trial 1 start. Image 2: trial 1 end.\\
Image 3: the start of the asked run.\\
Which side of the seesaw will go down, or will it stay balanced (settle within 3 degrees of level)? Reply with JSON only: \{"answer": "left", "right" or "balanced"\}}
\promptbox{R3-1 Seesaw, trial 3}{%
Balance the seesaw.\\
The right arm is 50 cm long (pivot to the end wall).\\
\textcolor{gray}{Boxes:\\
- A: mass 0.29 kg, size 5.5x5.5x5.5 cm, friction 0.10\\
- B: mass 1.24 kg, size 6.0x6.0x6.0 cm, friction 0.12 \quad [...]}\\
Reply with one action, as JSON only:\\
\{"action": "add/move/remove", "box": "A/B/C/D", "distance\_cm": 30\}\\[2pt]
Your earlier trials (angle\_deg: + = right side down):\\
\{"trial": 1, "action": "add", "box": "A", "distance\_cm": 24, "angle\_deg": -16.9\}\\
\{"trial": 2, "action": "add", "box": "B", "distance\_cm": 45, "angle\_deg": 16.2\}}
\promptbox{R3-2 Push, trial 3}{%
Push the object so it stops inside the green zone, in as few trials as possible.\\
The robot pushes the object forward at the speed you choose, then stops; the object moves on by itself. It can only push forward. If the object stops past the zone or leaves the mat, you start from the beginning. The black line on the mat marks the start.\\
\textcolor{gray}{Object:\\
- shape: box\\
- size: 5.0 x 5.1 x 4.0 cm (length along the push x width x height)\\
- mass: 0.066 kg\\
- friction on the mat: sliding 0.36}\\
Reply with one action, a push speed from 2 to 100 cm/s, as JSON only:\\
\{"push\_speed\_cm\_s": 40\}\\[2pt]
Your earlier pushes:\\
\{"trial": 1, "push\_speed\_cm\_s": 30\}\\
\{"trial": 2, "push\_speed\_cm\_s": 15\}\\
The image shows the object now.}

\promptbox{R3-3 Tool manipulation (Sharpa), round $k$}{%
Sweep the trash into the trash can.\\
Start with robot.spec(). Observe with robot.observe(); act with robot.submit(rows, dt); call robot.done() when you are finished.\\
Reply with one {`}{`}{`}python block; {`}robot{`} is already in scope (np, math, json too). print() output comes back to you.\\[2pt]
{-}{-}{-} ROUND 1: your code {-}{-}{-}\\
<code>\\
{-}{-}{-} output {-}{-}{-}\\
<printed output>\\
{[}...{]}\\
{-}{-}{-} ROUND $k$ {-}{-}{-} (the front view now is attached)}

\noindent\textbf{LLM judge.} We show the exact prompt used for the LLM-as-a-judge.
\promptbox{Judge prompt}{%
You grade one answer to a benchmark question. Do NOT solve the question and do not judge the reasoning: only read the model's final committed answer and compare it with the reference answer.\\[2pt]
- Ignore formatting: JSON or plain text, quotes, letter case, markdown, extra words or keys are all fine.\\
- Use the answer the model finally commits to, not intermediate guesses it later changed.\\
- If the reply never commits to a final answer (cut off, still thinking, or gives several different final answers), it is incorrect.\\[2pt]
The question ended with: <{}<{}<question tail>{}>{}>\\
Rule: <rule>\\
Reference answer: <reference>\\
Model reply (last part): <{}<{}<reply tail>{}>{}>\\[2pt]
Reply with JSON only: \{"final\_answer": <the model's final answer rewritten in the JSON reply format the question asks for, or null if there is none>, "correct": true or false\}}

\section{Dataset Details}
\label{sec:supp_data}
This section shows dataset examples (\cref{sec:supp_examples}), the data setup (\cref{sec:supp_setup}), and the evidence categories with per-step results (\cref{sec:supp_evidence}).

\subsection{Dataset Examples}
\label{sec:supp_examples}
We visualize four samples of our dataset in \cref{tab:supp_ex_r1,tab:supp_ex_r2,tab:supp_ex_r3}: each input image, with the question or setting and the ground-truth (GT) answer below.

\newlength{\exw}
\begin{table*}[tp]
\centering\scriptsize
\setlength{\tabcolsep}{0pt}
\setlength{\exw}{\dimexpr(\textwidth-6pt-27pt)*9/80\relax}
\caption{\textbf{R1 examples.} Four samples per task: the input image and the ground truth (GT).}
\label{tab:supp_ex_r1}
\begin{tabular}{@{}c@{\hspace{1.5pt}}c@{\hspace{9pt}}c@{\hspace{1.5pt}}c@{\hspace{9pt}}c@{\hspace{1.5pt}}c@{\hspace{9pt}}c@{\hspace{1.5pt}}c@{}}
\toprule
\multicolumn{2}{c}{Sample 1} & \multicolumn{2}{c}{Sample 2} & \multicolumn{2}{c}{Sample 3} & \multicolumn{2}{c}{Sample 4} \\
\cmidrule(lr){1-2} \cmidrule(lr){3-4} \cmidrule(lr){5-6} \cmidrule(lr){7-8}
Input & GT & Input & GT & Input & GT & Input & GT \\
\midrule
\multicolumn{8}{@{}l}{\rule{0pt}{2.2ex}\footnotesize\textbf{R1-1 Cup capacity}\quad \textcolor{gray}{input: side view (+ oblique view); GT: capacity order (filled render)}} \\[2pt]
\includegraphics[width=\exw]{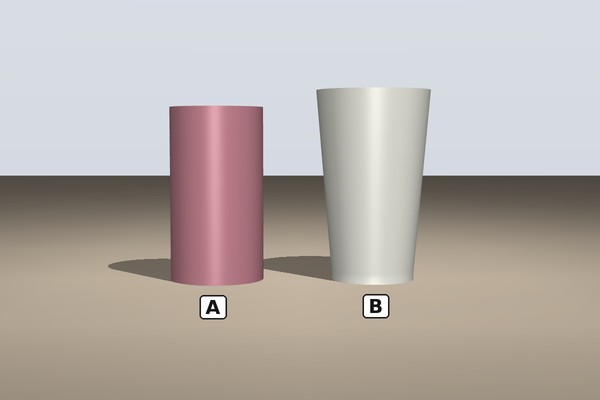} & \includegraphics[width=\exw]{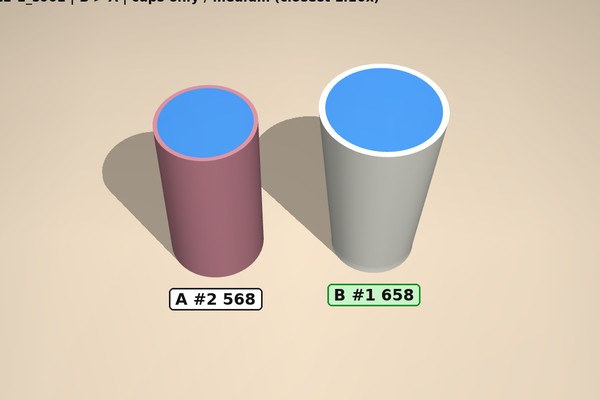} & \includegraphics[width=\exw]{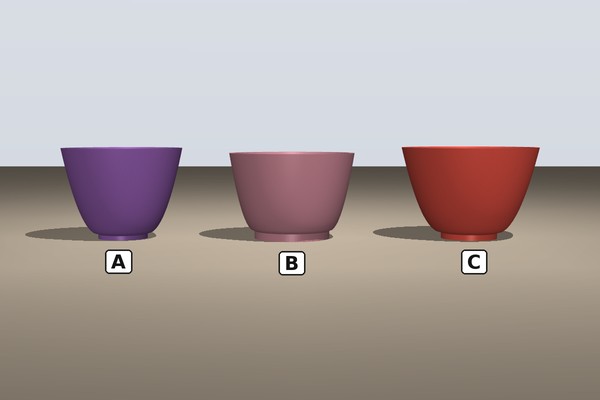} & \includegraphics[width=\exw]{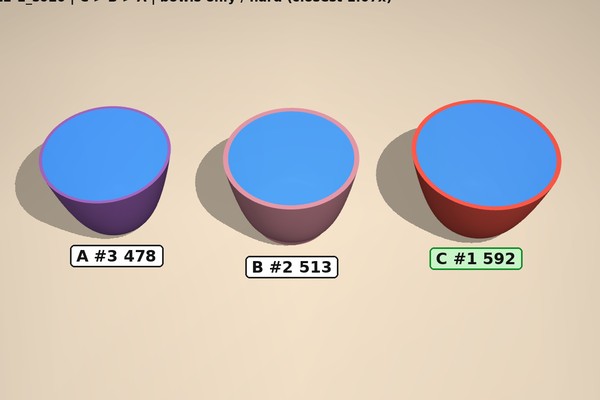} & \includegraphics[width=\exw]{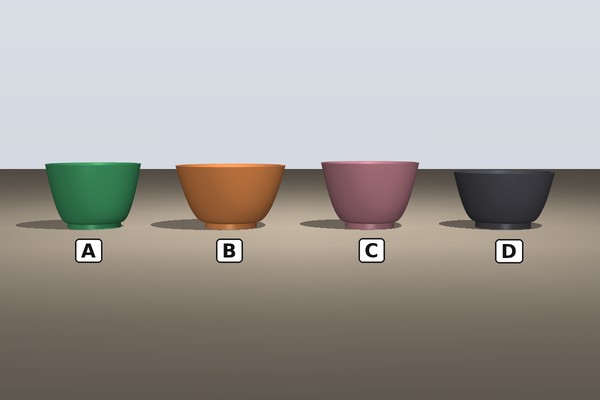} & \includegraphics[width=\exw]{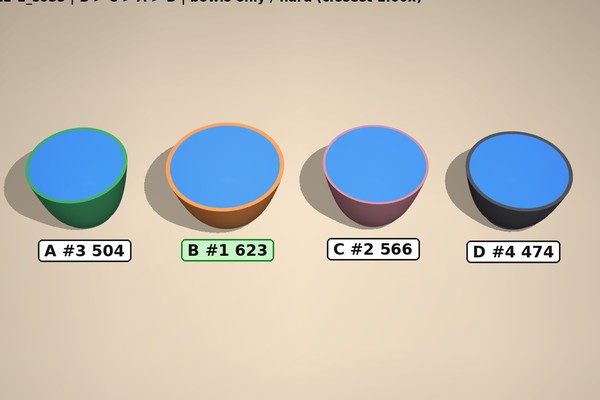} & \includegraphics[width=\exw]{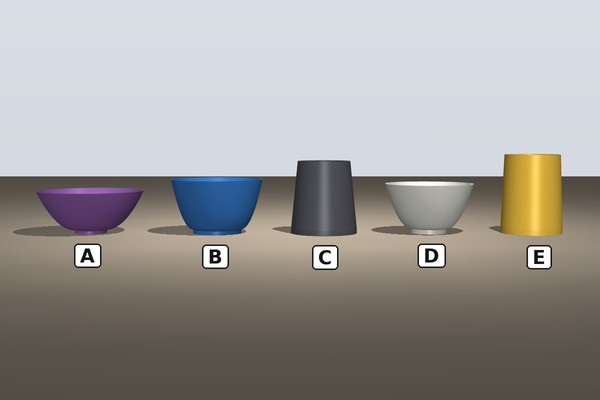} & \includegraphics[width=\exw]{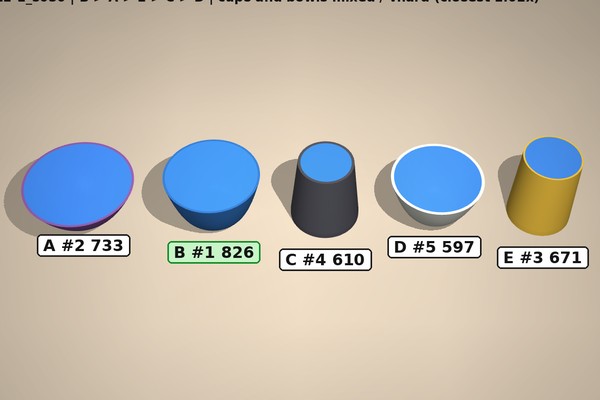} \\
\multicolumn{2}{c}{\textcolor{gray}{2 cups}} & \multicolumn{2}{c}{\textcolor{gray}{3 bowls}} & \multicolumn{2}{c}{\textcolor{gray}{4 bowls}} & \multicolumn{2}{c}{\textcolor{gray}{5 cups + bowls}} \\
\multicolumn{2}{c}{\textbf{B $>$ A}} & \multicolumn{2}{c}{\textbf{C $>$ B $>$ A}} & \multicolumn{2}{c}{\textbf{B $>$ C $>$ A $>$ D}} & \multicolumn{2}{c}{\textbf{B $>$ A $>$ E $>$ C $>$ D}} \\
\midrule
\multicolumn{8}{@{}l}{\rule{0pt}{2.2ex}\footnotesize\textbf{R1-2 Material type}\quad \textcolor{gray}{input: before + after a drop (after shown), 4 parameter options; GT: the option}} \\[2pt]
\includegraphics[width=\exw]{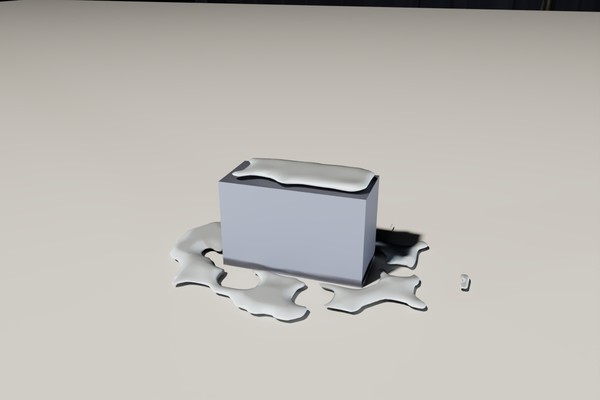} & \parbox[b][\dimexpr\exw*667/1000\relax][c]{\exw}{\centering\footnotesize\textbf{A: liquid}} & \includegraphics[width=\exw]{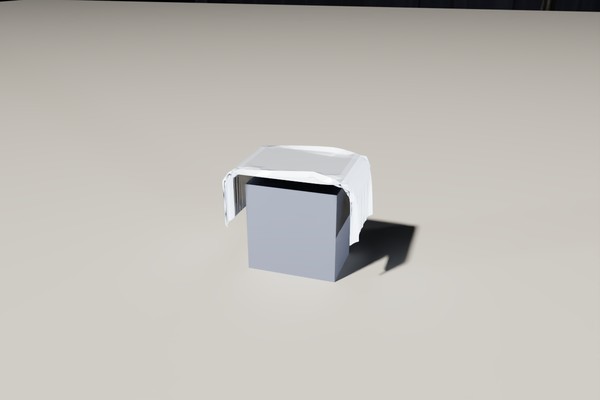} & \parbox[b][\dimexpr\exw*667/1000\relax][c]{\exw}{\centering\footnotesize\textbf{B: cloth}} & \includegraphics[width=\exw]{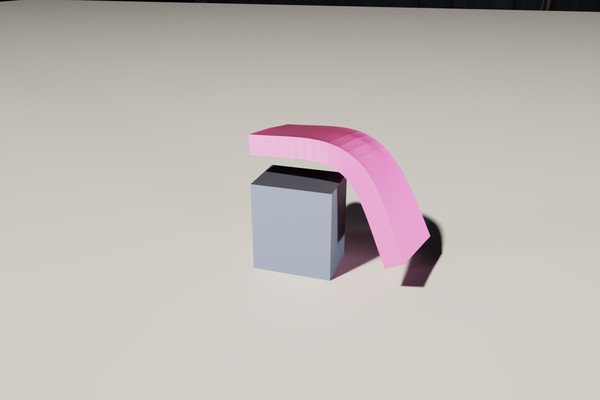} & \parbox[b][\dimexpr\exw*667/1000\relax][c]{\exw}{\centering\footnotesize\textbf{B: soft}} & \includegraphics[width=\exw]{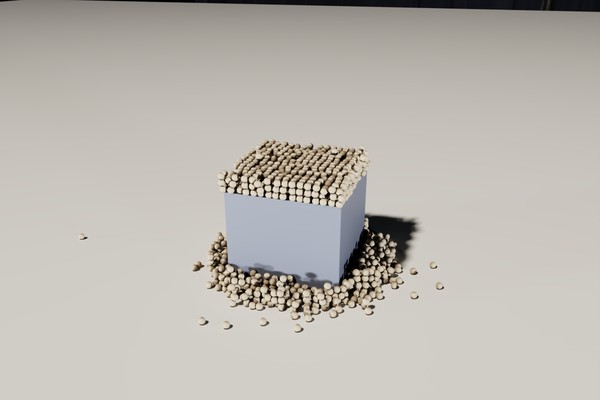} & \parbox[b][\dimexpr\exw*667/1000\relax][c]{\exw}{\centering\footnotesize\textbf{D: granular}} \\
\multicolumn{2}{c}{\textcolor{gray}{looks like stone}} & \multicolumn{2}{c}{\textcolor{gray}{looks like plastic}} & \multicolumn{2}{c}{\textcolor{gray}{looks like rubber}} & \multicolumn{2}{c}{\textcolor{gray}{looks like sand}} \\
\midrule
\multicolumn{8}{@{}l}{\rule{0pt}{2.2ex}\footnotesize\textbf{R1-3 Visible object state}\quad \textcolor{gray}{input: one view of a home scene; GT: open or not (zoom on the object)}} \\[2pt]
\includegraphics[width=\exw]{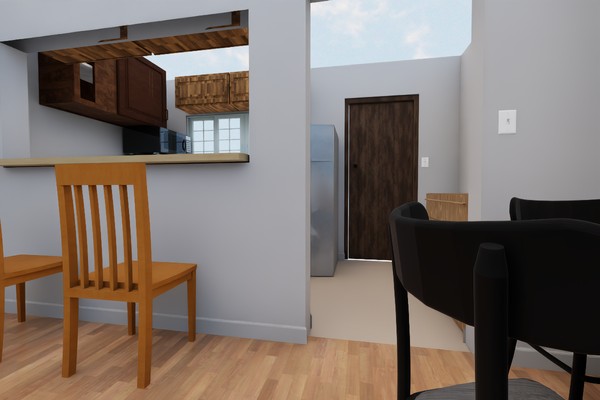} & \includegraphics[width=\exw]{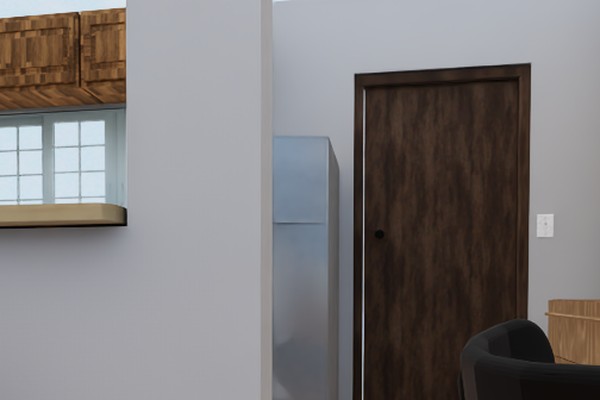} & \includegraphics[width=\exw]{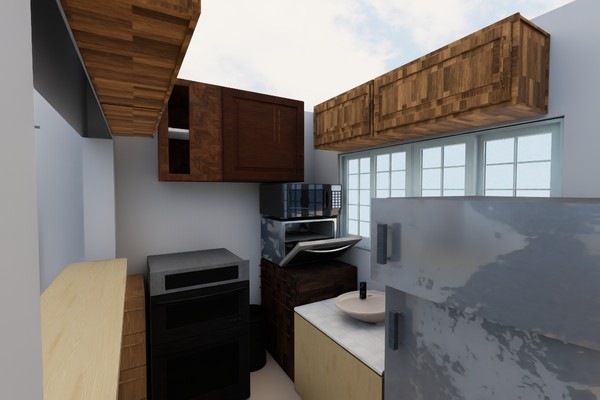} & \includegraphics[width=\exw]{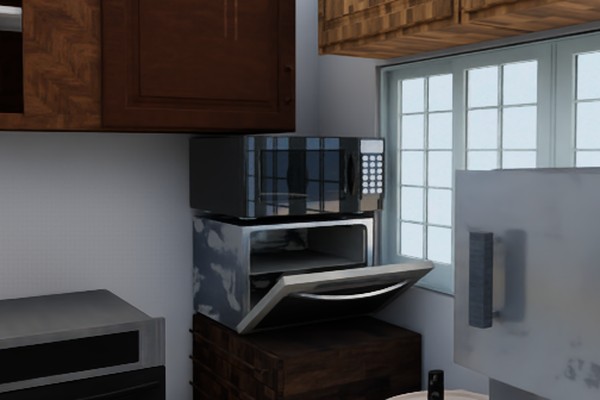} & \includegraphics[width=\exw]{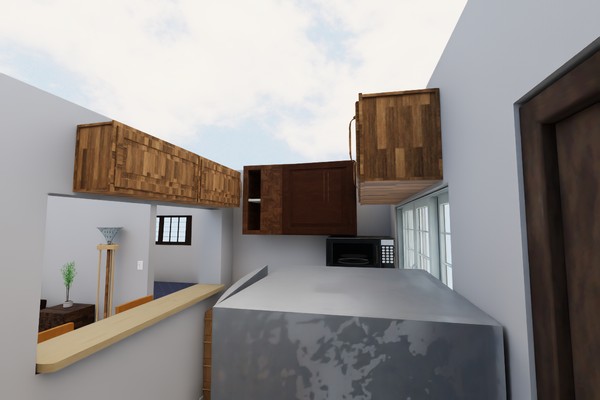} & \includegraphics[width=\exw]{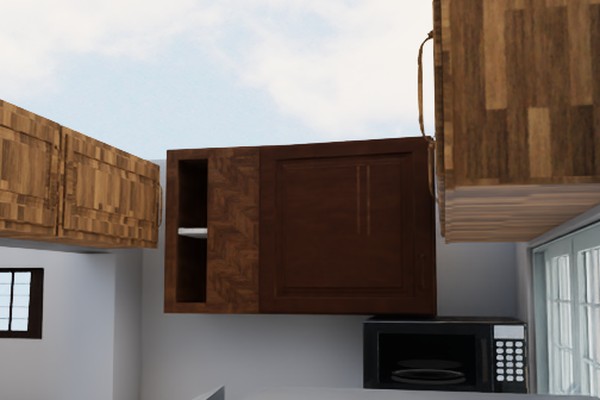} & \includegraphics[width=\exw]{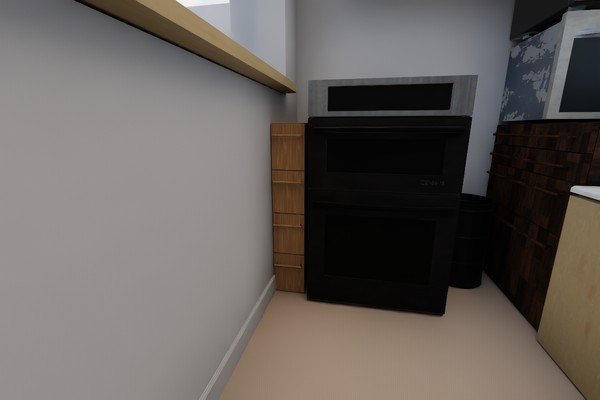} & \includegraphics[width=\exw]{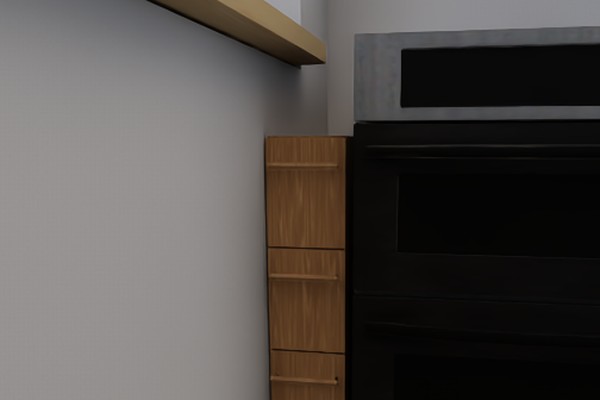} \\
\multicolumn{2}{c}{\textcolor{gray}{fridge door open?}} & \multicolumn{2}{c}{\textcolor{gray}{microwave door open?}} & \multicolumn{2}{c}{\textcolor{gray}{cabinet door open?}} & \multicolumn{2}{c}{\textcolor{gray}{drawer open?}} \\
\multicolumn{2}{c}{\textbf{yes}} & \multicolumn{2}{c}{\textbf{no}} & \multicolumn{2}{c}{\textbf{yes}} & \multicolumn{2}{c}{\textbf{no}} \\
\midrule
\multicolumn{8}{@{}l}{\rule{0pt}{2.2ex}\footnotesize\textbf{R1-4 Stability}\quad \textcolor{gray}{input: wide + close views; GT: falls or stays (simulated end)}} \\[2pt]
\includegraphics[width=\exw]{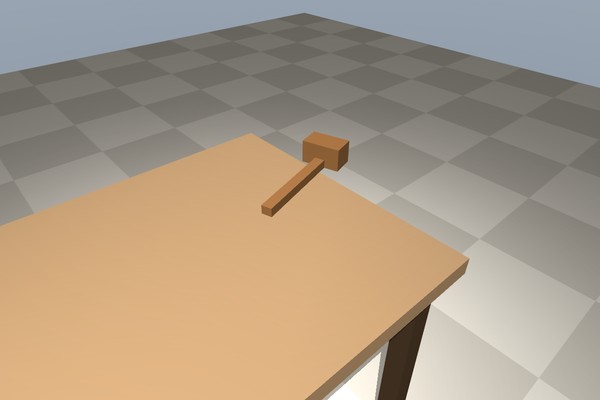} & \includegraphics[width=\exw]{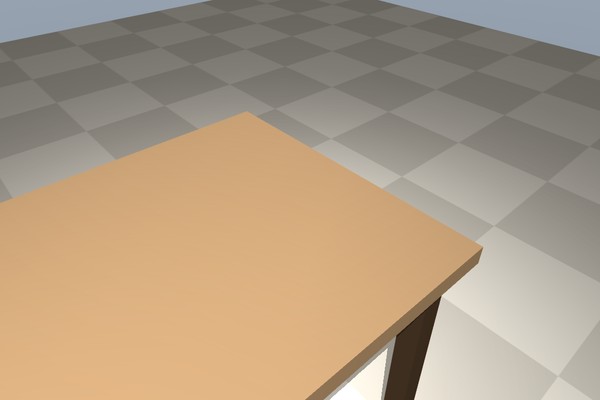} & \includegraphics[width=\exw]{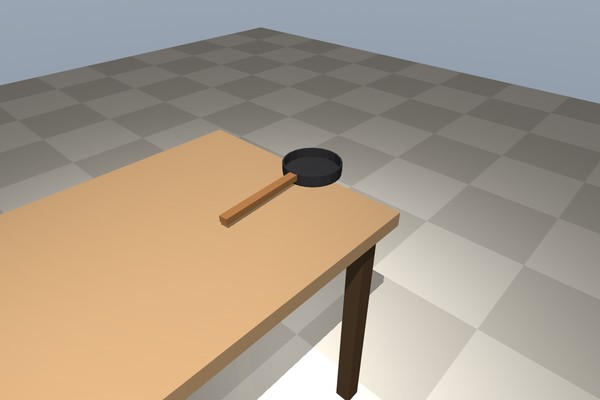} & \includegraphics[width=\exw]{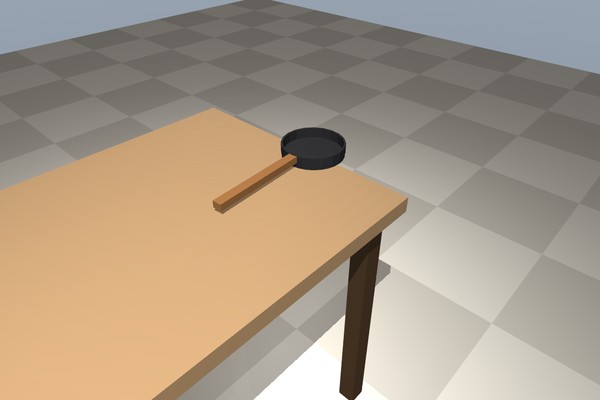} & \includegraphics[width=\exw]{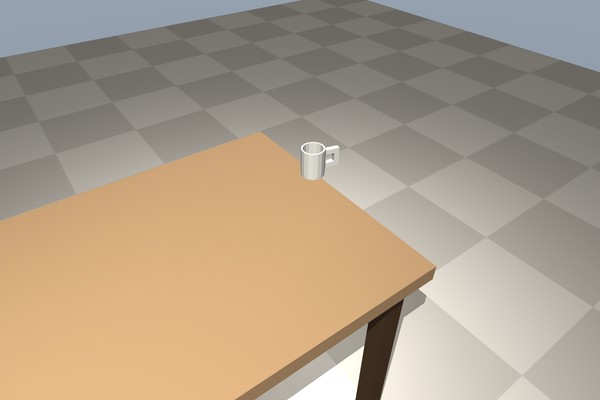} & \includegraphics[width=\exw]{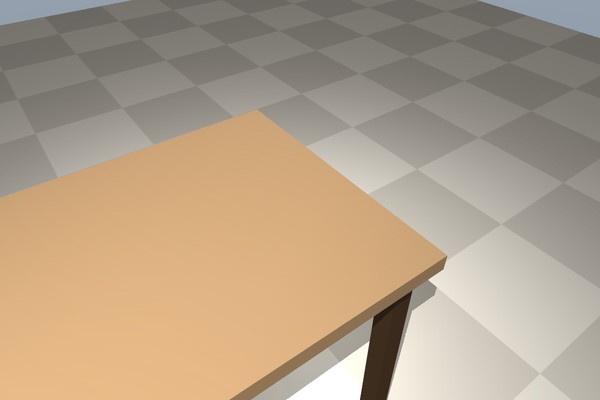} & \includegraphics[width=\exw]{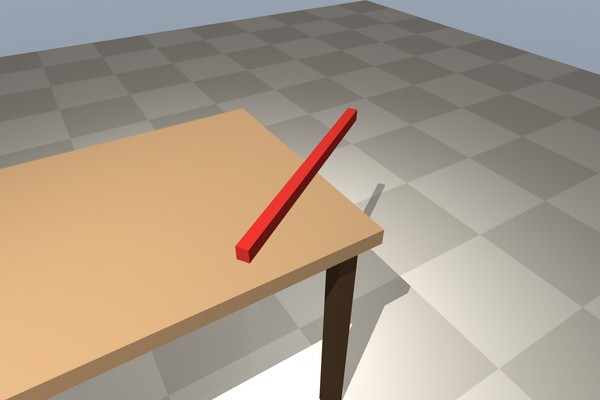} & \includegraphics[width=\exw]{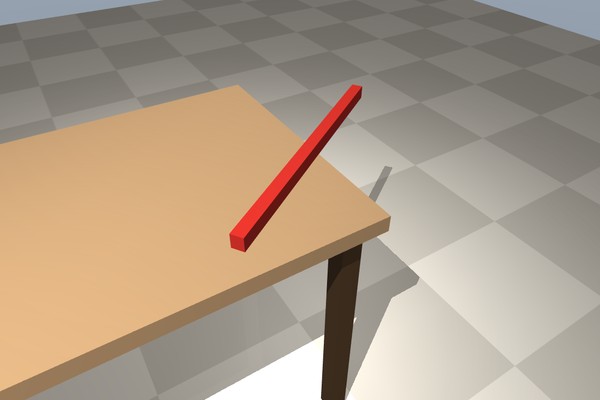} \\
\multicolumn{2}{c}{\textcolor{gray}{mallet: fall?}} & \multicolumn{2}{c}{\textcolor{gray}{frying pan: fall?}} & \multicolumn{2}{c}{\textcolor{gray}{mug: fall?}} & \multicolumn{2}{c}{\textcolor{gray}{bar: fall?}} \\
\multicolumn{2}{c}{\textbf{falls}} & \multicolumn{2}{c}{\textbf{stays}} & \multicolumn{2}{c}{\textbf{falls}} & \multicolumn{2}{c}{\textbf{stays}} \\
\bottomrule
\end{tabular}
\end{table*}

\begin{table*}[tp]
\centering\scriptsize
\setlength{\tabcolsep}{0pt}
\setlength{\exw}{\dimexpr(\textwidth-6pt-27pt)*9/80\relax}
\caption{\textbf{R2 examples.} One earlier trial is shown per sample; models see $k$ of them.}
\label{tab:supp_ex_r2}
\begin{tabular}{@{}c@{\hspace{1.5pt}}c@{\hspace{9pt}}c@{\hspace{1.5pt}}c@{\hspace{9pt}}c@{\hspace{1.5pt}}c@{\hspace{9pt}}c@{\hspace{1.5pt}}c@{}}
\toprule
\multicolumn{2}{c}{Sample 1} & \multicolumn{2}{c}{Sample 2} & \multicolumn{2}{c}{Sample 3} & \multicolumn{2}{c}{Sample 4} \\
\cmidrule(lr){1-2} \cmidrule(lr){3-4} \cmidrule(lr){5-6} \cmidrule(lr){7-8}
Input & GT & Input & GT & Input & GT & Input & GT \\
\midrule
\multicolumn{8}{@{}l}{\rule{0pt}{2.2ex}\footnotesize\textbf{R2-1 Seesaw prediction}\quad \textcolor{gray}{input: k earlier trials (start/end) + the asked start; GT: outcome of the asked run}} \\[2pt]
\includegraphics[width=\exw]{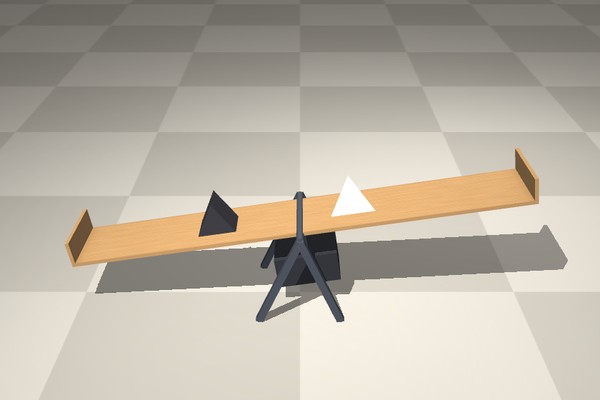} & \includegraphics[width=\exw]{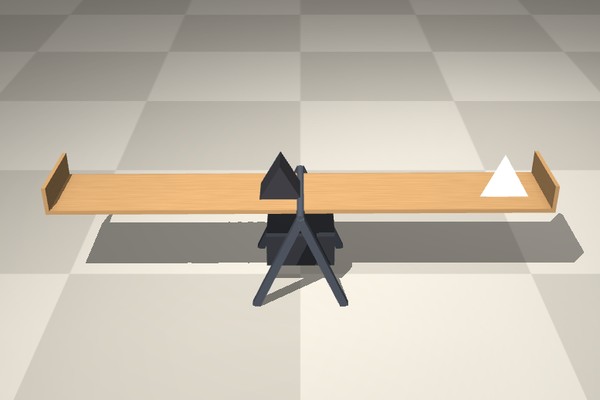} & \includegraphics[width=\exw]{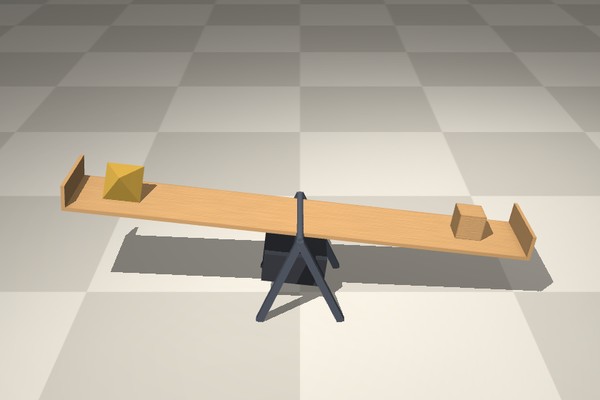} & \includegraphics[width=\exw]{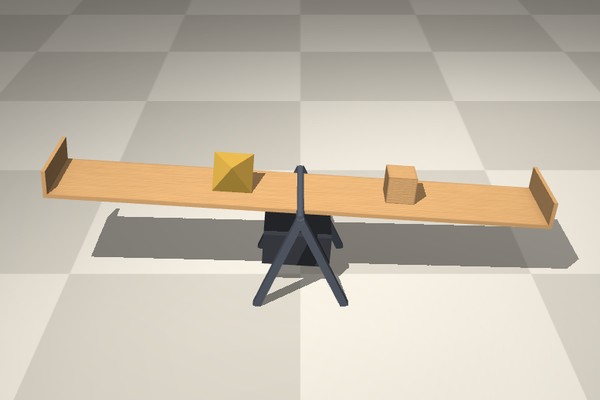} & \includegraphics[width=\exw]{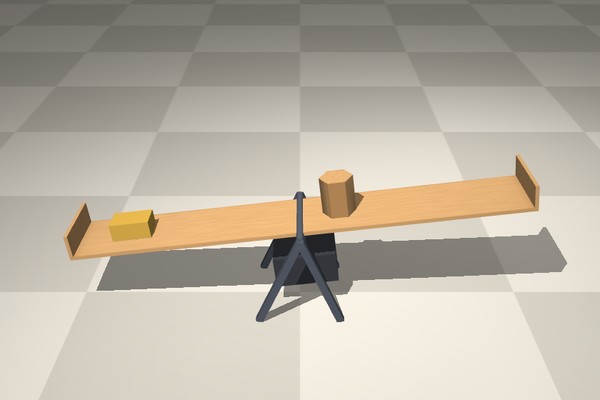} & \includegraphics[width=\exw]{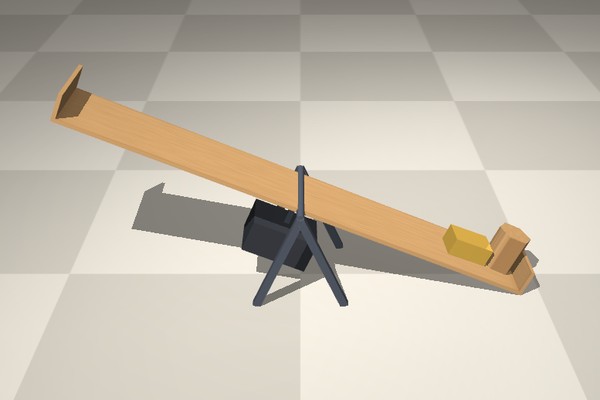} & \includegraphics[width=\exw]{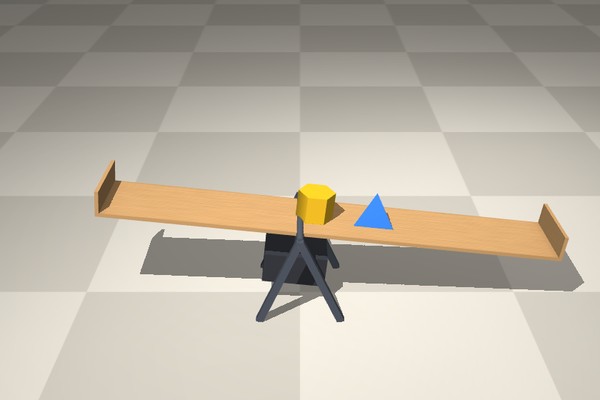} & \includegraphics[width=\exw]{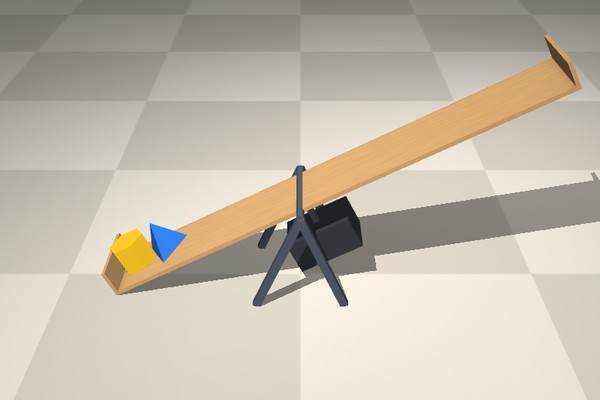} \\
\multicolumn{2}{c}{\textcolor{gray}{trial 1 end (of k)}} & \multicolumn{2}{c}{\textcolor{gray}{trial 1 end (of k)}} & \multicolumn{2}{c}{\textcolor{gray}{trial 1 end (of k)}} & \multicolumn{2}{c}{\textcolor{gray}{trial 1 end (of k)}} \\
\multicolumn{2}{c}{\textbf{balanced}} & \multicolumn{2}{c}{\textbf{right down}} & \multicolumn{2}{c}{\textbf{right down}} & \multicolumn{2}{c}{\textbf{left down}} \\
\midrule
\multicolumn{8}{@{}l}{\rule{0pt}{2.2ex}\footnotesize\textbf{R2-2 Plinko}\quad \textcolor{gray}{input: k drawn trial paths; GT: the bin of every entrance}} \\[2pt]
\includegraphics[width=\exw]{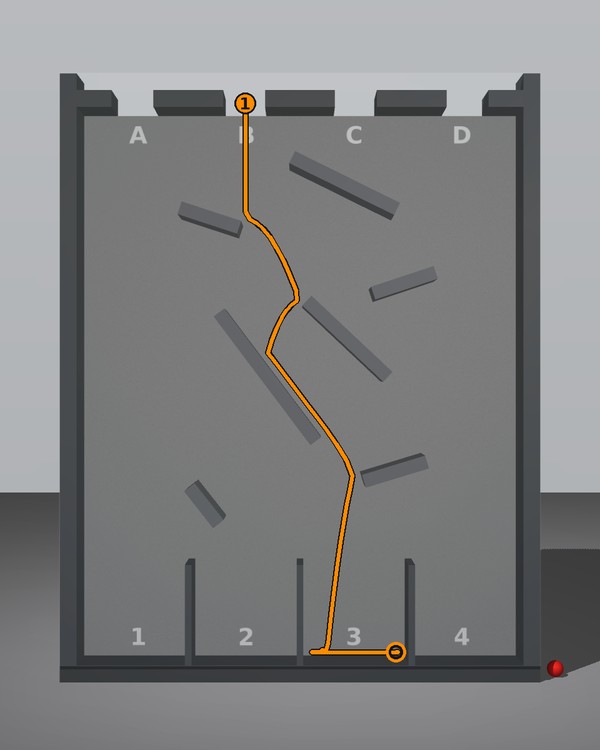} & \includegraphics[width=\exw]{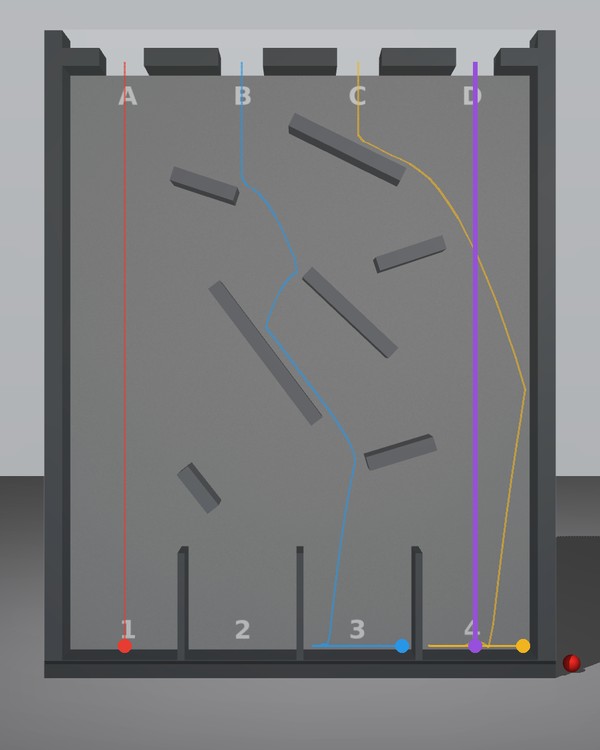} & \includegraphics[width=\exw]{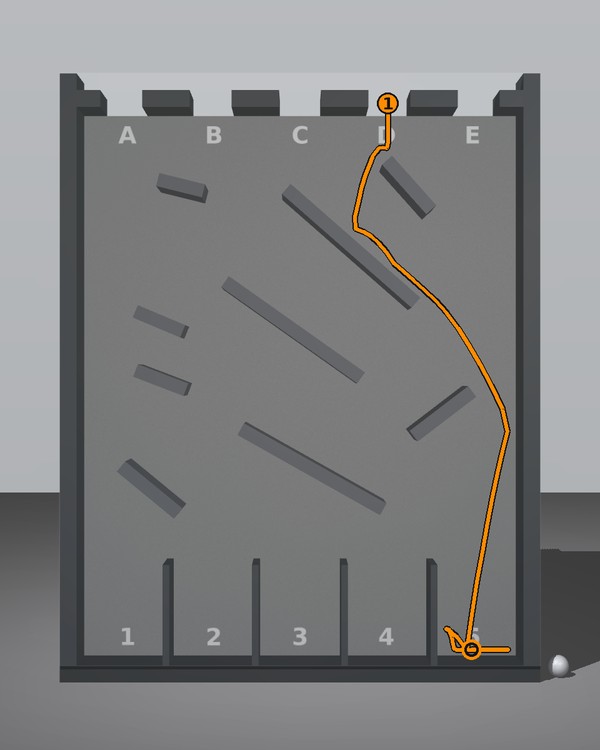} & \includegraphics[width=\exw]{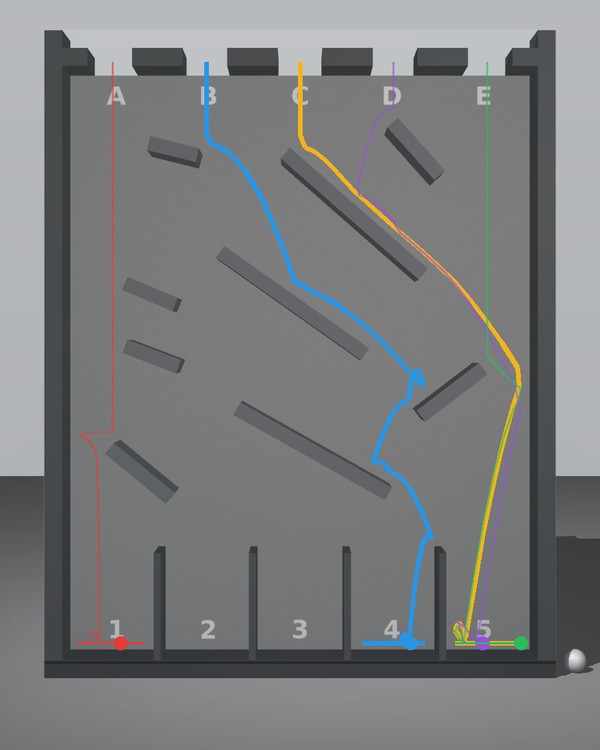} & \includegraphics[width=\exw]{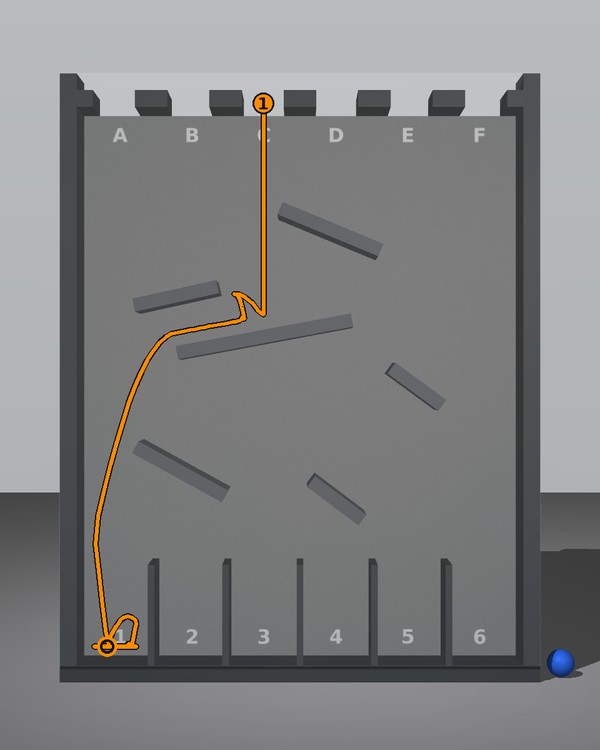} & \includegraphics[width=\exw]{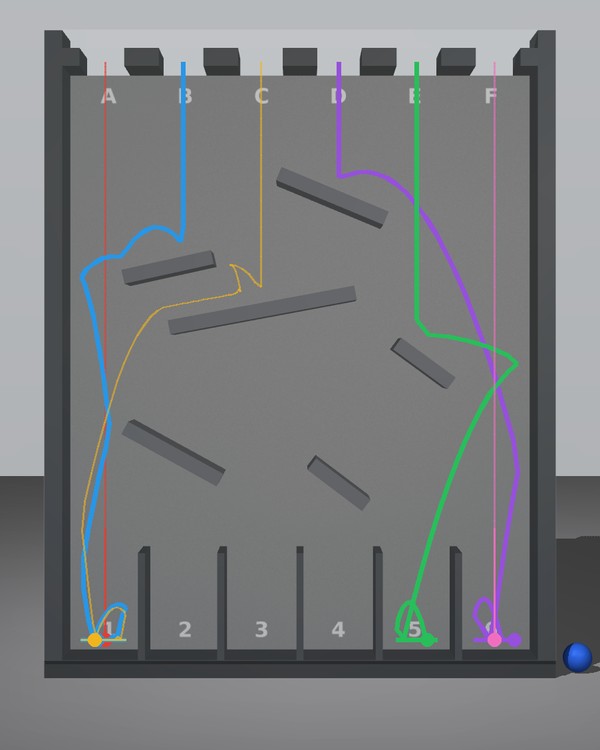} & \includegraphics[width=\exw]{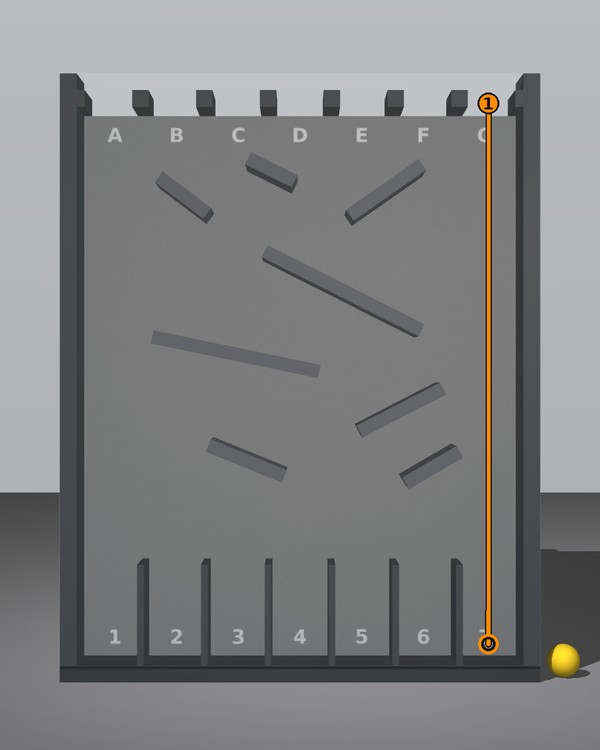} & \includegraphics[width=\exw]{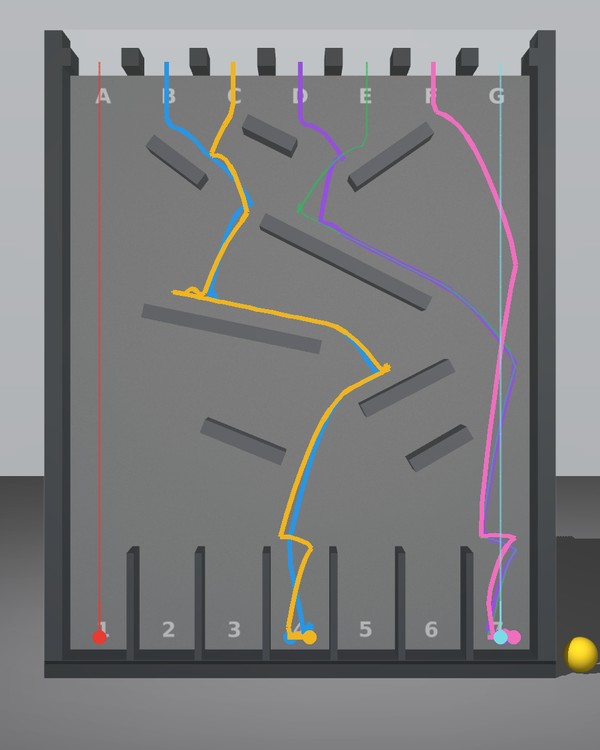} \\
\multicolumn{2}{c}{\textcolor{gray}{4 entrances, trial 1}} & \multicolumn{2}{c}{\textcolor{gray}{5 entrances, trial 1}} & \multicolumn{2}{c}{\textcolor{gray}{6 entrances, trial 1}} & \multicolumn{2}{c}{\textcolor{gray}{7 entrances, trial 1}} \\
\multicolumn{2}{c}{\textbf{bins A1 B3 C4 D4}} & \multicolumn{2}{c}{\textbf{bins A1 B4 C5 D5 E5}} & \multicolumn{2}{c}{\textbf{bins A1 B1 C1 D6 E5 F6}} & \multicolumn{2}{c}{\textbf{bins A1 B4 C4 D7 E7 F7 G7}} \\
\midrule
\multicolumn{8}{@{}l}{\rule{0pt}{2.2ex}\footnotesize\textbf{R2-3 Push prediction}\quad \textcolor{gray}{input: k earlier pushes (speed + end image); GT: stop band of a new speed}} \\[2pt]
\includegraphics[width=\exw]{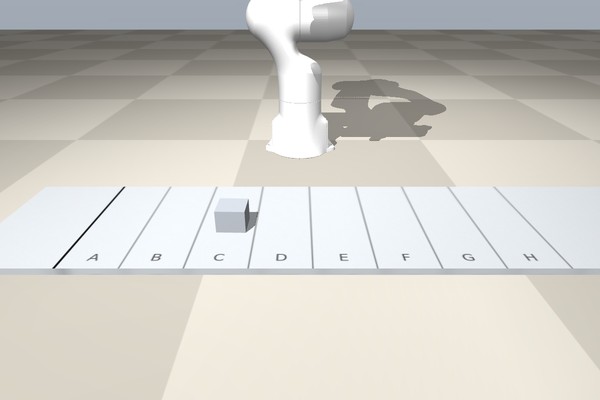} & \includegraphics[width=\exw]{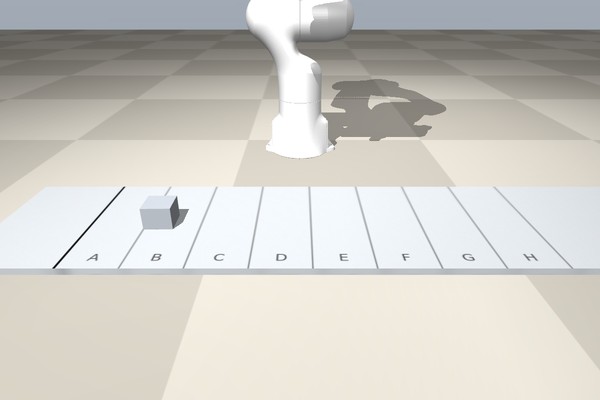} & \includegraphics[width=\exw]{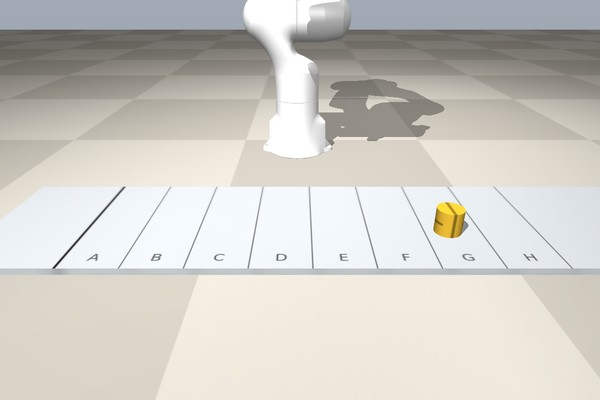} & \includegraphics[width=\exw]{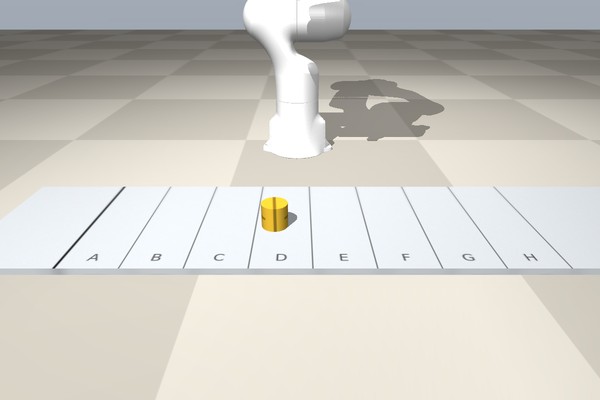} & \includegraphics[width=\exw]{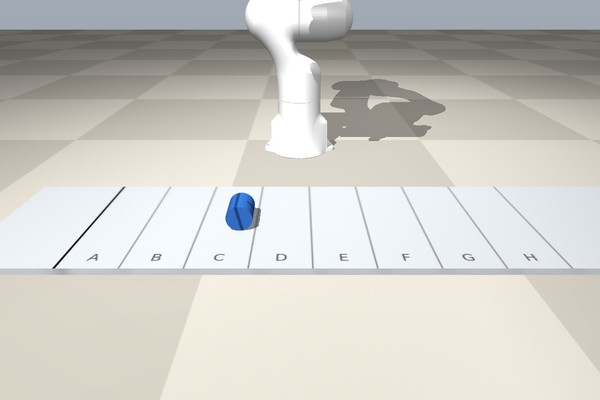} & \includegraphics[width=\exw]{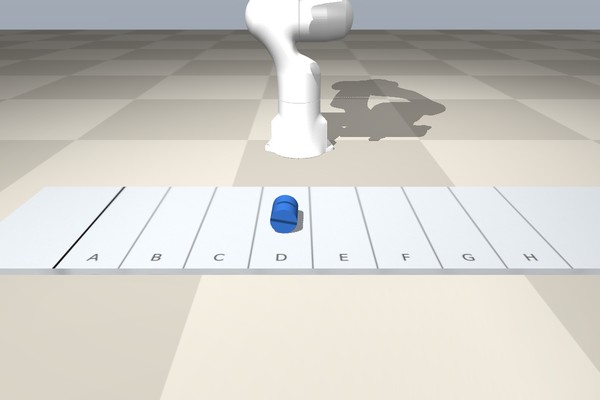} & \includegraphics[width=\exw]{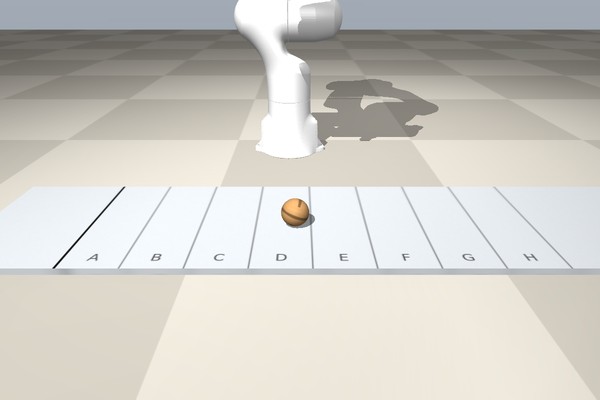} & \includegraphics[width=\exw]{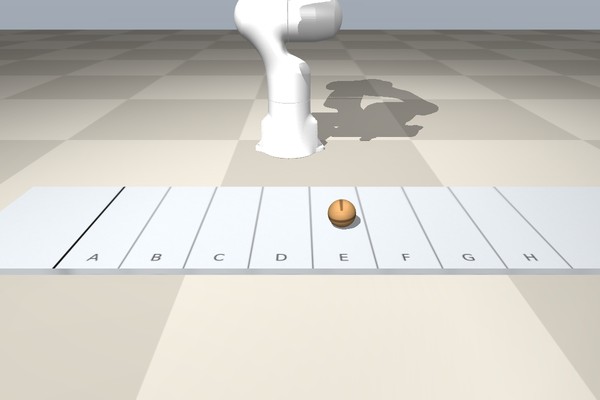} \\
\multicolumn{2}{c}{\textcolor{gray}{block: 88 cm/s $\rightarrow$ C}} & \multicolumn{2}{c}{\textcolor{gray}{puck: 100 cm/s $\rightarrow$ G}} & \multicolumn{2}{c}{\textcolor{gray}{roller: 76 cm/s $\rightarrow$ C}} & \multicolumn{2}{c}{\textcolor{gray}{ball: 64 cm/s $\rightarrow$ D}} \\
\multicolumn{2}{c}{\textbf{56 cm/s $\rightarrow$ B}} & \multicolumn{2}{c}{\textbf{76 cm/s $\rightarrow$ D}} & \multicolumn{2}{c}{\textbf{84 cm/s $\rightarrow$ D}} & \multicolumn{2}{c}{\textbf{72 cm/s $\rightarrow$ E}} \\
\bottomrule
\end{tabular}
\end{table*}

\begin{table*}[tp]
\centering\scriptsize
\setlength{\tabcolsep}{0pt}
\setlength{\exw}{\dimexpr(\textwidth-6pt-27pt)*9/80\relax}
\caption{\textbf{R3 examples.} GT for R3-1/R3-2: an oracle solution. GT for R3-3/R3-4: the success rule (hidden from the model) and the end of a scripted tool run.}
\label{tab:supp_ex_r3}
\begin{tabular}{@{}c@{\hspace{1.5pt}}c@{\hspace{9pt}}c@{\hspace{1.5pt}}c@{\hspace{9pt}}c@{\hspace{1.5pt}}c@{\hspace{9pt}}c@{\hspace{1.5pt}}c@{}}
\toprule
\multicolumn{2}{c}{Sample 1} & \multicolumn{2}{c}{Sample 2} & \multicolumn{2}{c}{Sample 3} & \multicolumn{2}{c}{Sample 4} \\
\cmidrule(lr){1-2} \cmidrule(lr){3-4} \cmidrule(lr){5-6} \cmidrule(lr){7-8}
Input & GT & Input & GT & Input & GT & Input & GT \\
\midrule
\multicolumn{8}{@{}l}{\rule{0pt}{2.2ex}\footnotesize\textbf{R3-1 Seesaw balancing}\quad \textcolor{gray}{input: start view, then one view per trial; GT: a balancing action}} \\[2pt]
\includegraphics[width=\exw]{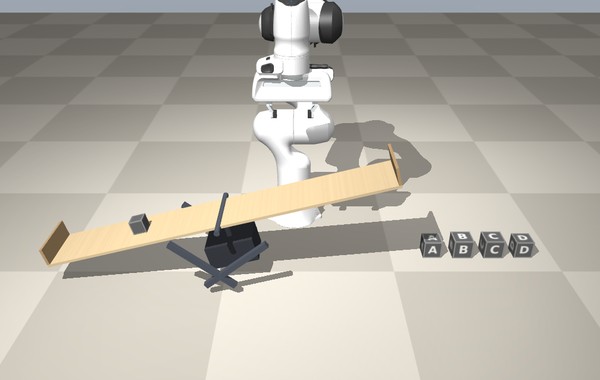} & \includegraphics[width=\exw]{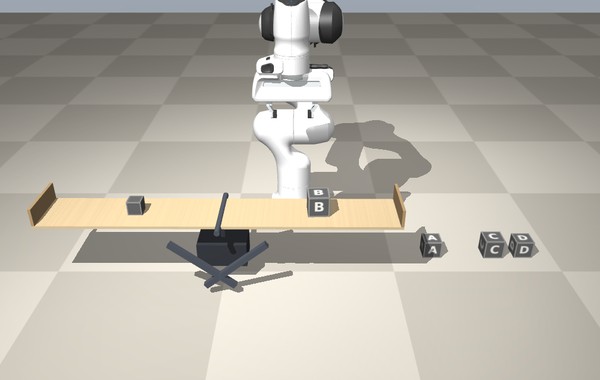} & \includegraphics[width=\exw]{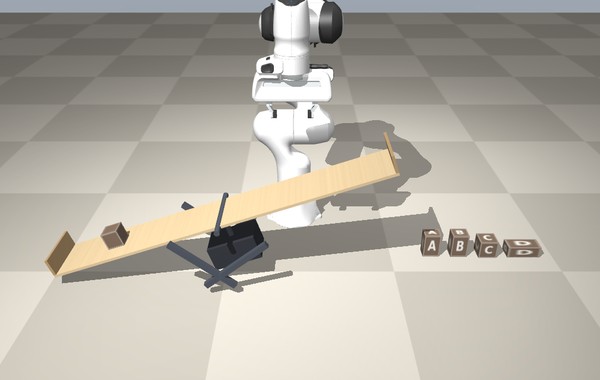} & \includegraphics[width=\exw]{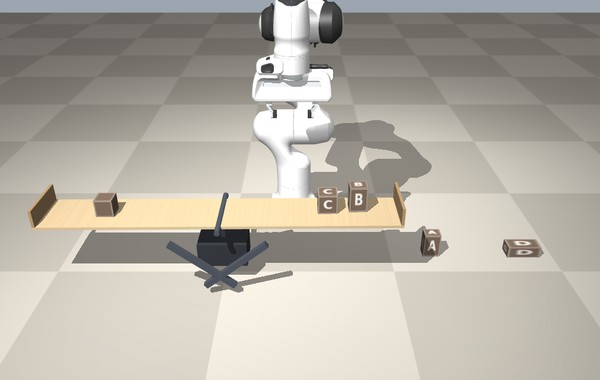} & \includegraphics[width=\exw]{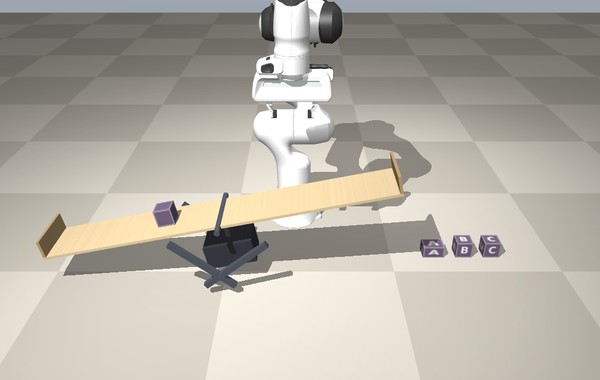} & \includegraphics[width=\exw]{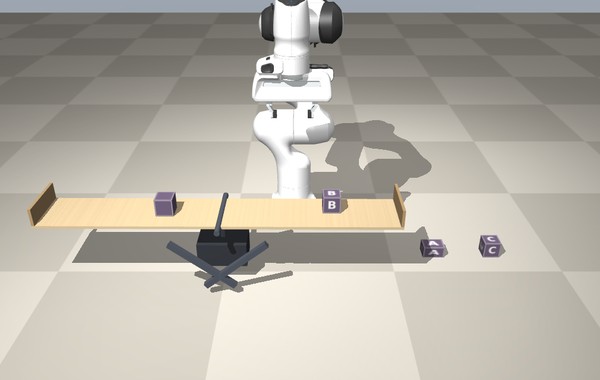} & \includegraphics[width=\exw]{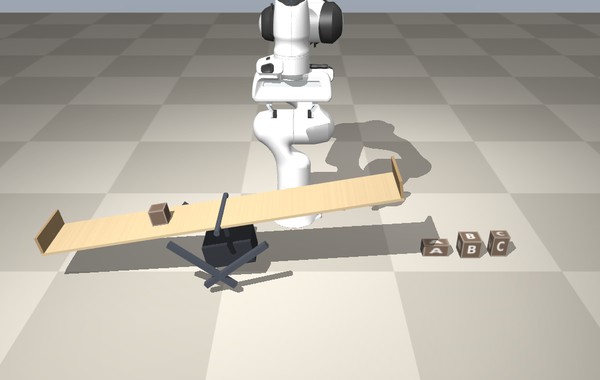} & \includegraphics[width=\exw]{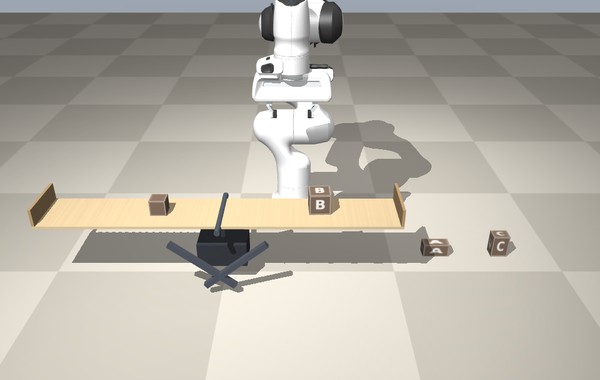} \\
\multicolumn{2}{c}{\textcolor{gray}{twins, 4 boxes}} & \multicolumn{2}{c}{\textcolor{gray}{two-box, 4 boxes}} & \multicolumn{2}{c}{\textcolor{gray}{mixed, 3 boxes}} & \multicolumn{2}{c}{\textcolor{gray}{slippery, 3 boxes}} \\
\multicolumn{2}{c}{\textbf{add B at 31 cm}} & \multicolumn{2}{c}{\textbf{add B at 41.5, C at 29.8 cm}} & \multicolumn{2}{c}{\textbf{add B at 31.5 cm}} & \multicolumn{2}{c}{\textbf{add B at 29 cm}} \\
\midrule
\multicolumn{8}{@{}l}{\rule{0pt}{2.2ex}\footnotesize\textbf{R3-2 Box pushing}\quad \textcolor{gray}{input: start view, then one view per push; GT: oracle pushes, end state}} \\[2pt]
\includegraphics[width=\exw]{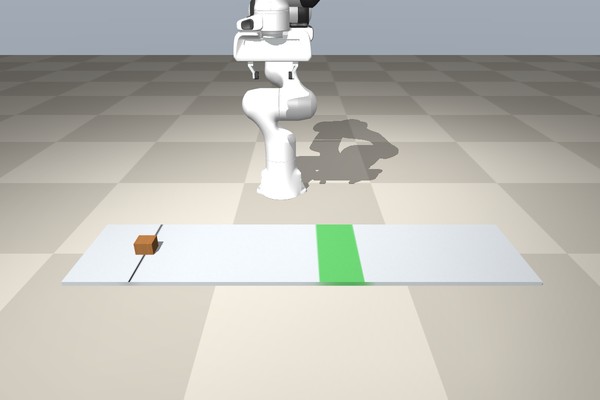} & \includegraphics[width=\exw]{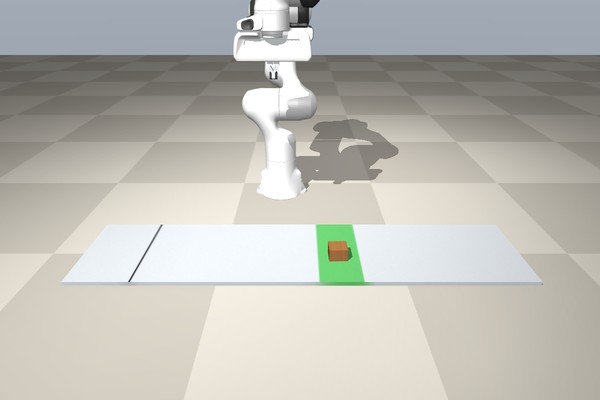} & \includegraphics[width=\exw]{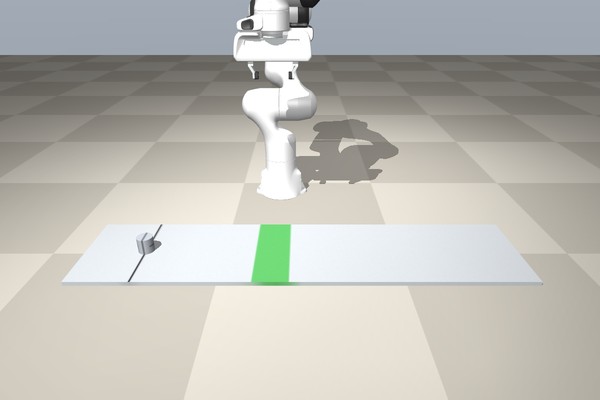} & \includegraphics[width=\exw]{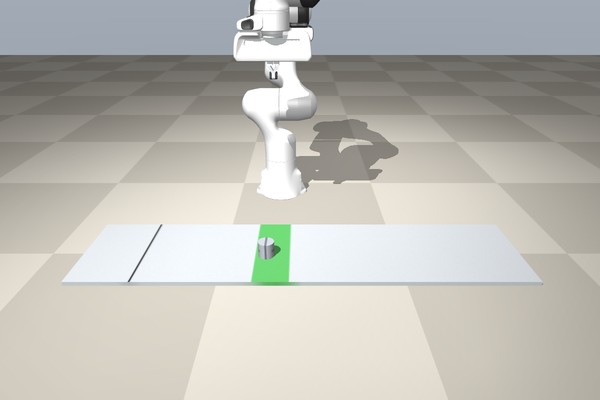} & \includegraphics[width=\exw]{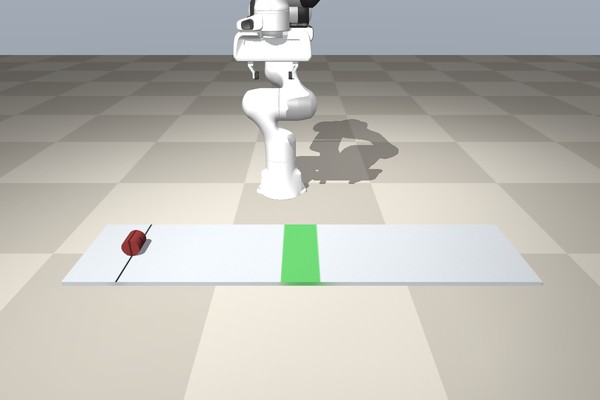} & \includegraphics[width=\exw]{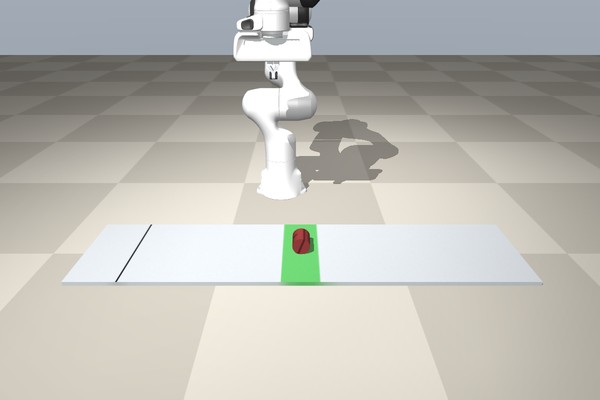} & \includegraphics[width=\exw]{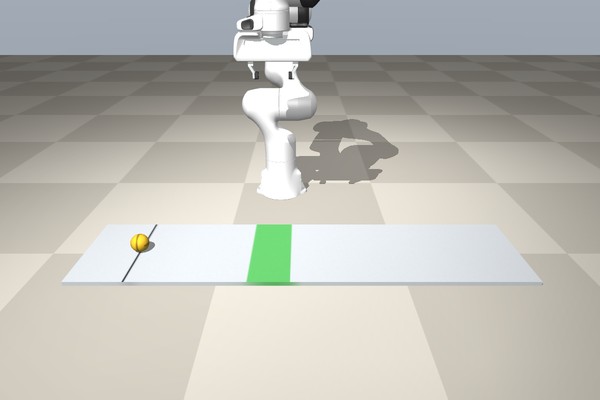} & \includegraphics[width=\exw]{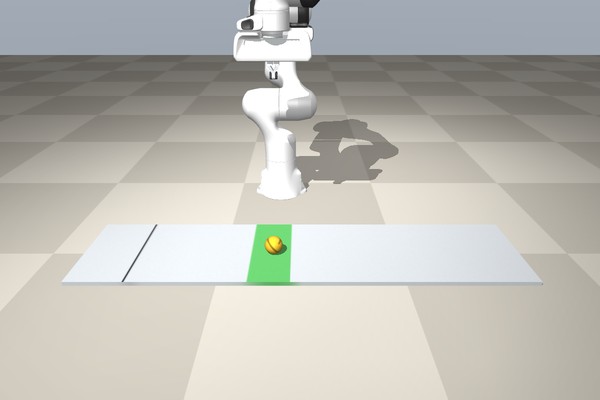} \\
\multicolumn{2}{c}{\textcolor{gray}{small wood block}} & \multicolumn{2}{c}{\textcolor{gray}{small metal puck}} & \multicolumn{2}{c}{\textcolor{gray}{small rubber roller}} & \multicolumn{2}{c}{\textcolor{gray}{small plastic ball}} \\
\multicolumn{2}{c}{\textbf{oracle: 100 $\rightarrow$ 36 cm/s}} & \multicolumn{2}{c}{\textbf{oracle: 83 cm/s}} & \multicolumn{2}{c}{\textbf{oracle: 74 $\rightarrow$ 30 cm/s}} & \multicolumn{2}{c}{\textbf{oracle: 52 cm/s}} \\
\midrule
\multicolumn{8}{@{}l}{\rule{0pt}{2.2ex}\footnotesize\textbf{R3-3 Tool manip.: low level}\quad \textcolor{gray}{input: wide + top views, joint-position API; GT: success rule (scripted tool, end)}} \\[2pt]
\includegraphics[width=\exw]{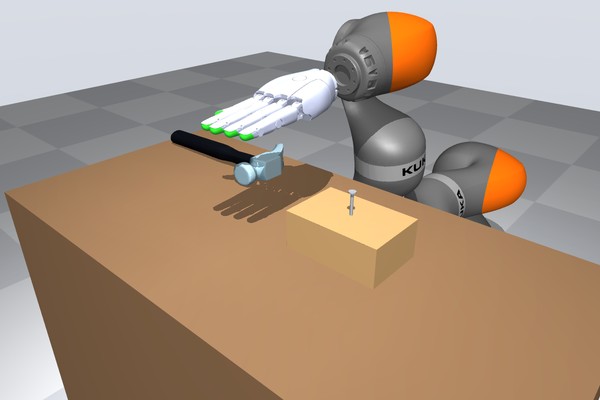} & \includegraphics[width=\exw]{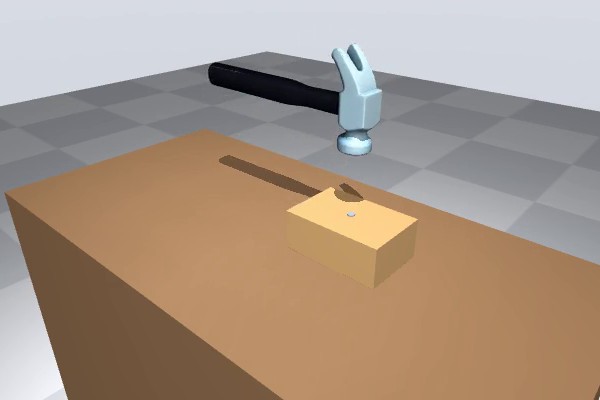} & \includegraphics[width=\exw]{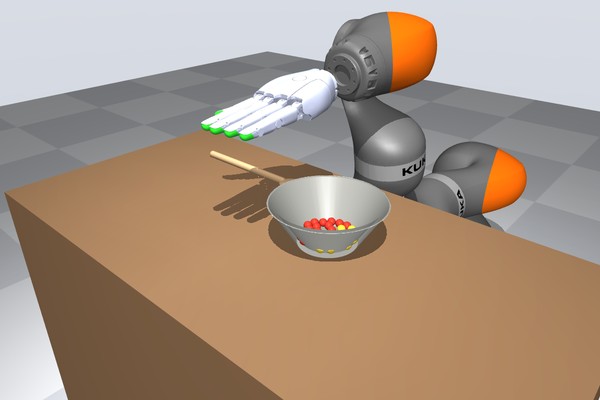} & \includegraphics[width=\exw]{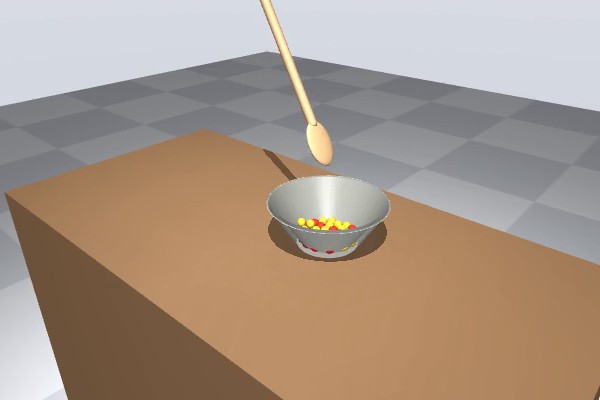} & \includegraphics[width=\exw]{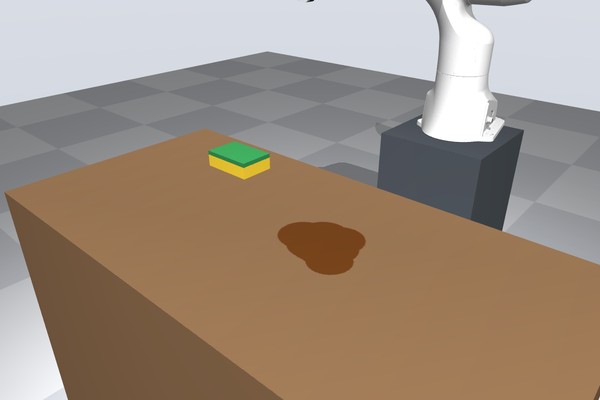} & \includegraphics[width=\exw]{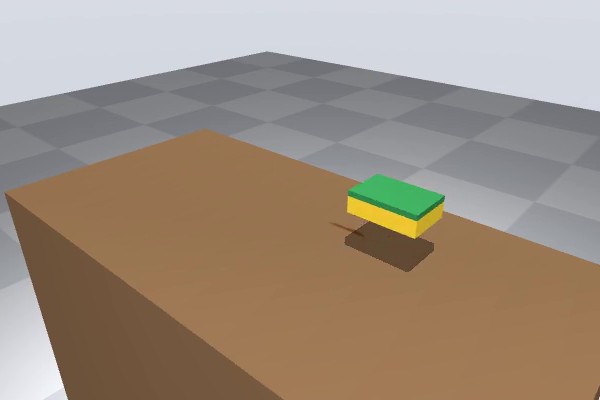} & \includegraphics[width=\exw]{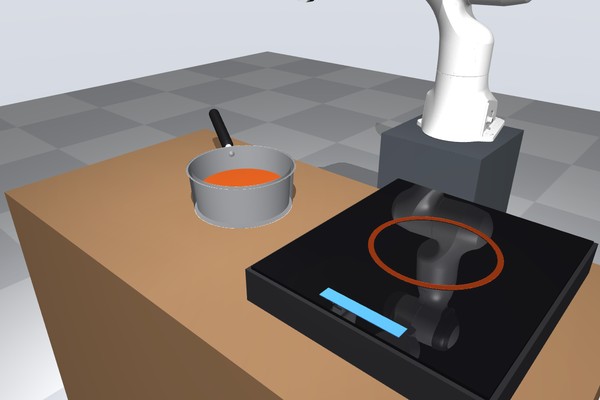} & \includegraphics[width=\exw]{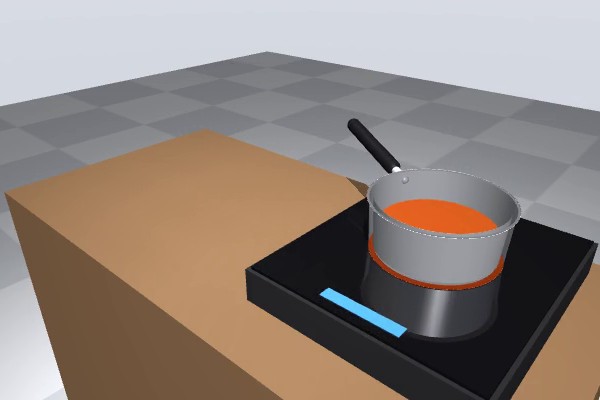} \\
\multicolumn{2}{c}{\textcolor{gray}{Sharpa: hammer a nail}} & \multicolumn{2}{c}{\textcolor{gray}{Sharpa: stir a bowl}} & \multicolumn{2}{c}{\textcolor{gray}{Franka: wipe a spill}} & \multicolumn{2}{c}{\textcolor{gray}{Franka: pan to stove}} \\
\multicolumn{2}{c}{\textbf{nail $\leq$ 2 mm proud}} & \multicolumn{2}{c}{\textbf{colours mixed ($\geq$ 0.8)}} & \multicolumn{2}{c}{\textbf{$\leq$ 10\% of spill left}} & \multicolumn{2}{c}{\textbf{pan on burner, food in}} \\
\midrule
\multicolumn{8}{@{}l}{\rule{0pt}{2.2ex}\footnotesize\textbf{R3-4 Tool manip.: high level}\quad \textcolor{gray}{input: wide + top views, skill API; GT: success rule (scripted tool, end)}} \\[2pt]
\includegraphics[width=\exw]{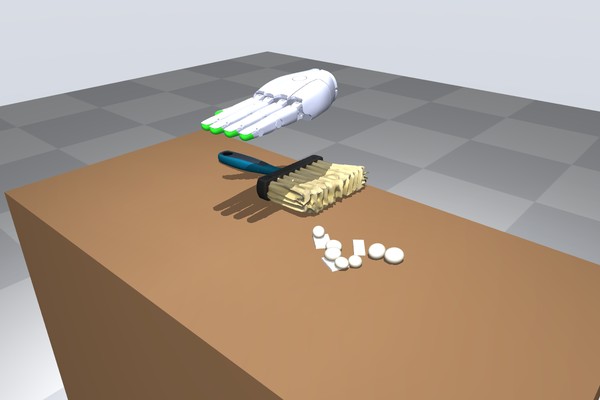} & \includegraphics[width=\exw]{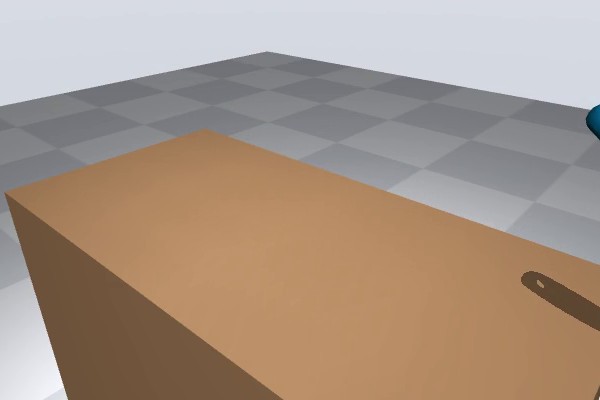} & \includegraphics[width=\exw]{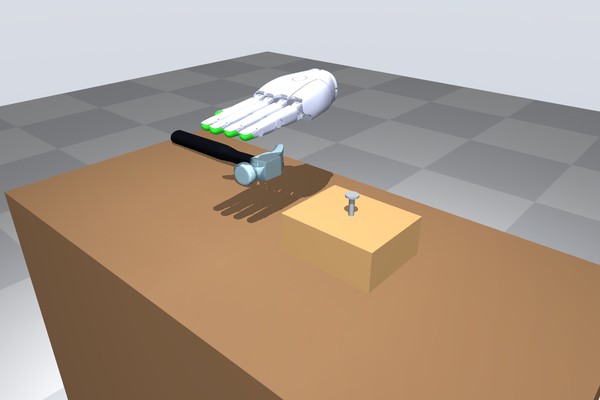} & \includegraphics[width=\exw]{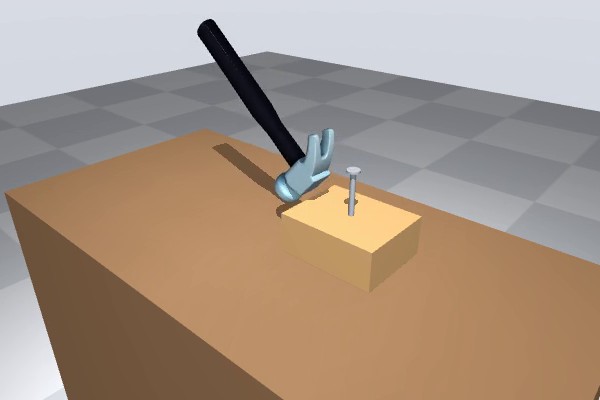} & \includegraphics[width=\exw]{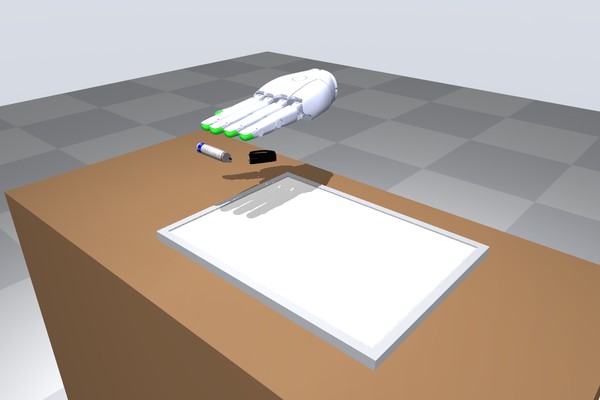} & \includegraphics[width=\exw]{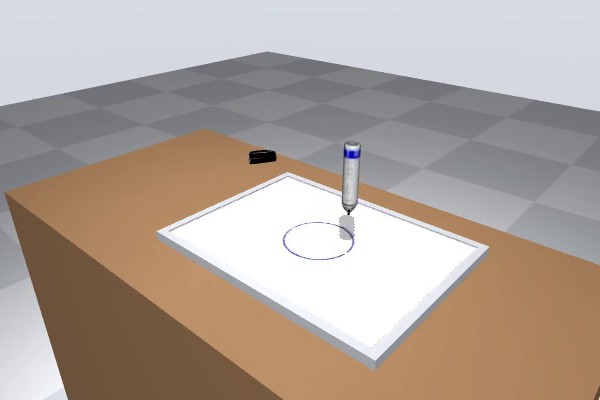} & \includegraphics[width=\exw]{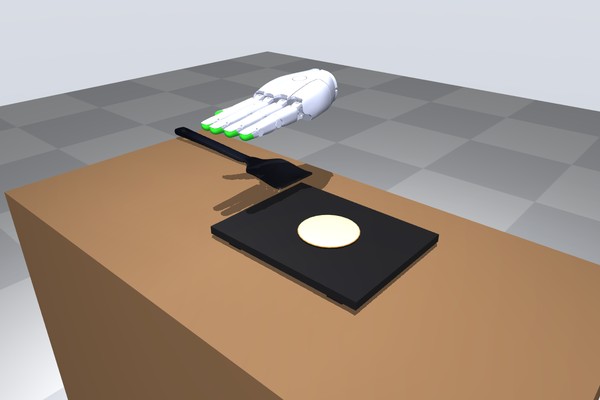} & \includegraphics[width=\exw]{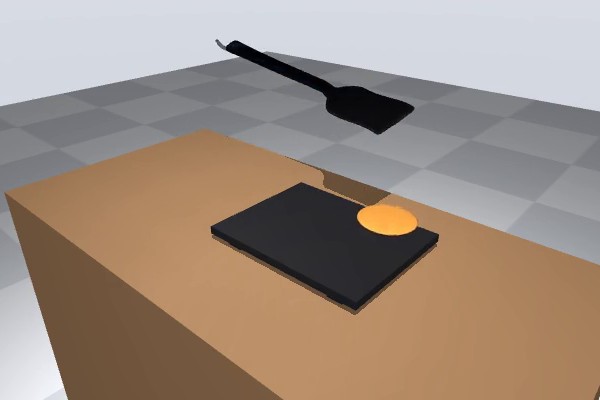} \\
\multicolumn{2}{c}{\textcolor{gray}{Sharpa: sweep trash}} & \multicolumn{2}{c}{\textcolor{gray}{Sharpa: pull a nail}} & \multicolumn{2}{c}{\textcolor{gray}{Sharpa: draw a circle}} & \multicolumn{2}{c}{\textcolor{gray}{Sharpa: flip a pancake}} \\
\multicolumn{2}{c}{\textbf{$\geq$ 8/10 trash in the can}} & \multicolumn{2}{c}{\textbf{$\leq$ 1 cm of nail left in}} & \multicolumn{2}{c}{\textbf{one closed round ring}} & \multicolumn{2}{c}{\textbf{cooked side up}} \\
\bottomrule
\end{tabular}
\end{table*}

\subsection{Data Setup}
\label{sec:supp_setup}
\paragraph{R3 robot APIs.} In R3-1 and R3-2, a scripted Franka executes one JSON action with IK. In R3-3 and R3-4, the model writes Python that calls \texttt{robot.*}. \cref{tab:supp_api} lists every call and its return value.

\begin{table*}[t]
\centering\scriptsize
\setlength{\tabcolsep}{4pt}
\renewcommand{\arraystretch}{1.1}
\caption{\textbf{Robot APIs.} Robot API details used in R3 tasks.}
\label{tab:supp_api}
\begin{tabularx}{\textwidth}{@{}l>{\ttfamily\raggedright\arraybackslash}p{0.34\textwidth}X@{}}
\toprule
& \normalfont Call & Returns \\
\midrule
\multicolumn{3}{@{}l}{\textit{R3-1, R3-2: one JSON action per trial (scripted Franka)}}\\
R3-1 & \{"action": "add/move/remove", "box": "B", "distance\_cm": 30\} & settled angle (deg), boxes that fell off, new image \\
R3-2 & \{"push\_speed\_cm\_s": 40\} & distance moved (cm), new image \\
\midrule
\multicolumn{3}{@{}l}{\textit{Shared by R3-3 and R3-4 (Python)}}\\
& robot.spec() & JSON: robot, world frame, cameras (intrinsics, extrinsics), task rules, time budget \\
& robot.observe(cameras=("wide",), seconds=0) & RGB, depth, robot state, tool pose, task objects (\eg, trash positions), time \\
& robot.done() & ends the episode; the task is judged now \\
\midrule
\multicolumn{3}{@{}l}{\textit{R3-3 low level: joint positions (iiwa + Sharpa hand, or Franka + gripper)}}\\
& robot.submit(rows, dt=0.02) & runs joint targets; \texttt{rows}: $T{\times}29$ (Sharpa: 7 arm + 22 hand) or $T{\times}8$ (Franka: 7 arm + gripper width). Returns observation + executed rows, clipped, error \\
& robot.kinematics(fk=q) & palm pose (+ 5 fingertips) for Sharpa; gripper TCP pose for Franka \\
& robot.kinematics(ik=\{pos, quat, q0\}) & 7 arm joints, position error (mm), rotation error (deg) \\
& \normalfont robot state in \texttt{observe()} & joint positions and velocities, palm/TCP pose, tool pose, contacts, tool force (N) \\
\midrule
\multicolumn{3}{@{}l}{\textit{R3-4 high level: skills (floating Sharpa hand, no arm)}}\\
& robot.grasp(point, approach, axis, grip) & held, touching, grip force (N); or held = false + reason. \texttt{grip}: power or pinch \\
& robot.move(to, tool\_point, speed) & straight-line move of the hand (or of a tool point) to \texttt{to}. Returns holding, touching, palm pose, tool pose \\
& robot.rotate(axis, degrees, about) & turns hand + tool about an axis. Returns as \texttt{move} \\
& robot.release() & opens the hand, backs off 6 cm \\
& dry\_run=True \normalfont(grasp, move, rotate) & checks only, nothing moves: ok, or ok = false + reason \\
\bottomrule
\end{tabularx}
\end{table*}

\subsection{Evidence Categories and Per-Step Results}
\label{sec:supp_evidence}
\begin{figure}[t]
    \centering
    \includegraphics[width=\columnwidth]{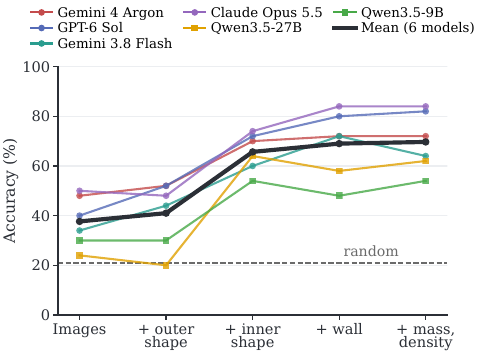}
    \caption{\textbf{R1-1 cup capacity, evidence released step by step.} Thick line: mean across all models. Models use relevant information when it is given, and the biggest gain comes when evidence of the inner shape is given.}
    \label{fig:r1_cup_line}
\end{figure}

\begin{figure*}[t]
\centering
\includegraphics[width=\textwidth]{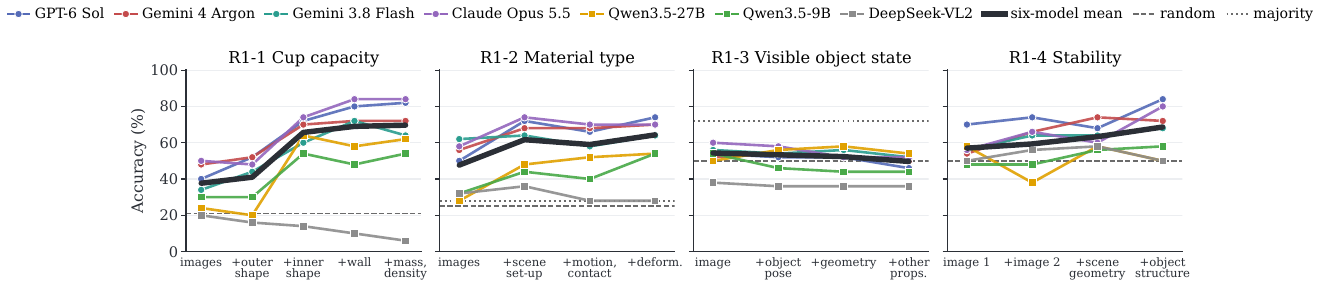}
\caption{\textbf{R1 accuracy at each evidence step.} Each step adds one category (\cref{tab:supp_evidence}) to the steps before it; 50 items per task, LLM-judged. Circles: proprietary, squares: open-weight models; thick black: six-model mean (all but DeepSeek-VL2).}
\label{fig:supp_r1_ladder}
\end{figure*}

\cref{tab:supp_evidence} lists the evidence steps. In R1, each step adds one category of simulator values and is a separate request with the same images and question; we remove parameters that would give the answer directly (volume capacity for the cup capacity task). The R3 oracle runs add one block of object properties to the task text.
\cref{fig:supp_r1_ladder} gives every model's accuracy at every step. \cref{fig:r1_cup_line} follows each model through the cup capacity steps.

\begin{table*}[p]
\centering\scriptsize
\setlength{\tabcolsep}{3pt}
\caption{\textbf{Evidence steps per task.} Each ``+'' line adds one category (its simulator parameters) to the lines above it.}
\label{tab:supp_evidence}
\begin{tabularx}{\textwidth}{@{}l>{\raggedright\arraybackslash}X@{}}
\toprule
Task & Evidence added, step by step \\
\midrule
R1-1 Cup capacity & + image 1, 2 (side, oblique views) \\
 & + outer shape (outer\_height, outer\_rim\_diameter, outer\_bottom\_diameter) \\
 & + inner shape (inner\_depth, inner\_rim\_diameter) \\
 & + wall structure (inner\_floor\_height, wall\_thickness, base\_thickness) \\
 & + physical properties (position, cup\_mass, cup\_density, shell\_volume, principal\_inertia) \\
\addlinespace[2pt]
R1-2 Material type & + image 1, 2 (at release, 1.0\,s later) \\
 & + scene set up (simulator settings, initial\_size\_cm, shape, pedestal\_top\_size\_cm, pedestal\_height\_cm, release\_height\_above\_pedestal\_cm) \\
 & + motion \& contact (com\_initial\_m, com\_final\_m, com\_drop\_cm, final\_lowest\_point\_height\_cm, final\_highest\_point\_height\_cm, mass\_fraction\_on\_pedestal\_top, mass\_fraction\_below\_pedestal\_top, mass\_fraction\_on\_table, touches\_table) \\
 & + deformation (final\_bbox\_size\_cm, nonrigid\_deformation\_rms\_cm, max\_point\_deviation\_from\_rigid\_cm) \\
\addlinespace[2pt]
R1-3 Visible state & + image 1 (wide view of the room) \\
 & + object pose (model, position\_m, orientation\_euler\_deg) \\
 & + geometry (size\_m) \\
 & + other properties (mass\_kg, temperature\_C, cavity\_volume\_mL, contained\_particles, contained\_liquid\_volume\_mL, cavity\_fill\_fraction, toggled\_on) \\
\addlinespace[2pt]
R1-4 Stability & + image 1 (wide view) \\
 & + image 2 (close-up of the overhang) \\
 & + scene geometry \& spatial state (table, obj\_pose, friction, gravity) \\
 & + object structure (obj\_mass, parts\_shape, parts\_mass) \\
\midrule
R2-1 Seesaw & + observation $k$, $k=1,\dots,10$ (trial $k$ start and end images) \\
\addlinespace[2pt]
R2-2 Plinko & + trial $k$, $k=1,2,3$ (trial $k$ path drawn on the board) \\
 & + ball (plain board, ball\_size, ball\_mass, bounce, friction) \\
\addlinespace[2pt]
R2-3 Push & + observation $k$, $k=1,\dots,10$ (push $k$: push\_speed\_cm\_s, end image) \\
\midrule
R3-1 Seesaw (oracle) & + box properties (per movable box: mass, size, friction) \\
\addlinespace[2pt]
R3-2 Push (oracle) & + object properties (shape, size, mass, friction; + rolling for balls and rollers) \\
\bottomrule
\end{tabularx}

\vspace{14pt}
\footnotesize\setlength{\tabcolsep}{4.5pt}
\caption{\textbf{Main-paper Tab.~2 with 95\% confidence intervals (\%).} Gray: 95\% bootstrap interval (10{,}000 resamples of the 50 items). Exact match equals the judged score on every task except Plinko.}
\label{tab:supp_ci}
\begin{tabular}{ll*{7}{r}}
\toprule
ID & Task & \modelhead{GPT-6}{Sol} & \modelhead{Gemini 4}{Argon} & \modelhead{Gemini 3.8}{Flash} & \modelhead{Claude}{Opus 5.5} & \modelhead{Qwen3.5}{27B} & \modelhead{Qwen3.5}{9B} & \modelhead{DeepSeek}{VL2}\\
\midrule
R1-1 & Cup capacity
& \scci{40.0}{[26, 54]} & \scci{\underline{48.0}}{[34, 62]} & \scci{34.0}{[22, 48]} & \scci{\textbf{50.0}}{[36, 64]} & \scci{24.0}{[12, 36]} & \scci{30.0}{[18, 44]} & \scci{20.0}{[10, 32]} \\
R1-2 & Material type
& \scci{50.0}{[36, 64]} & \scci{56.0}{[42, 70]} & \scci{\textbf{62.0}}{[48, 76]} & \scci{\underline{58.0}}{[44, 72]} & \scci{28.0}{[16, 40.1]} & \scci{32.0}{[20, 46]} & \scci{32.0}{[20, 46]} \\
R1-3 & Visible object state
& \scci{54.0}{[40, 68]} & \scci{52.0}{[38, 66]} & \scci{\underline{56.0}}{[42, 70]} & \scci{\textbf{60.0}}{[46, 72]} & \scci{50.0}{[36, 64]} & \scci{54.0}{[40, 68]} & \scci{38.0}{[26, 52]} \\
R1-4 & Stability
& \scci{\textbf{70.0}}{[56, 82]} & \scci{54.0}{[40, 68]} & \scci{56.0}{[42, 70]} & \scci{56.0}{[42, 70]} & \scci{\underline{58.0}}{[44, 72]} & \scci{48.0}{[34, 62]} & \scci{50.0}{[36, 64]} \\
\midrule
R2-1 & Seesaw prediction
& \scci{\textbf{64.0}}{[50, 78]} & \scci{\underline{56.0}}{[42, 70]} & \scci{52.0}{[38, 66]} & \scci{\underline{56.0}}{[42, 70]} & \scci{52.0}{[38, 66]} & \scci{50.0}{[36, 64]} & \scci{32.0}{[20, 46]} \\
R2-2 & Plinko
& \scci{\textbf{64.1}}{[56.3, 71.5]} & \scci{\underline{52.1}}{[45, 59.1]} & \scci{39.8}{[32, 47.8]} & \scci{46.6}{[39.3, 54]} & \scci{29.9}{[23.2, 36.9]} & \scci{24.6}{[19.1, 30.4]} & \scci{6.8}{[2.5, 12.1]} \\
R2-3 & Push prediction
& \scci{\underline{70.0}}{[56, 82]} & \scci{\textbf{72.0}}{[60, 84]} & \scci{\textbf{72.0}}{[60, 84]} & \scci{56.0}{[42, 70]} & \scci{\underline{70.0}}{[58, 82]} & \scci{34.0}{[22, 48]} & \scci{0.0}{[0, 0]} \\
\bottomrule

\end{tabular}
\end{table*}

\section{Result Details}
\label{sec:supp_results}
This section reports 95\% confidence intervals with exact-match scores (\cref{sec:supp_ci}), shows how answers flip as evidence is added (\cref{sec:supp_flips}), and gives tool-manipulation rollouts (\cref{sec:supp_tools}).

\subsection{Results with 95\% Confidence Intervals}
\label{sec:supp_ci}
\cref{tab:supp_ci} gives 95\% bootstrap confidence intervals for main-paper Tab.~2 with DeepSeek-VL2 added.

\subsection{Answer Flips Across Evidence Steps}
\label{sec:supp_flips}
Each condition is a separate request with strictly more evidence than the one before. For every scene and pair of consecutive conditions, \cref{fig:flips} shows the share of wrong answers that turn right (corrections) and of right answers that turn wrong (regressions). The six models other than DeepSeek-VL2 correct at similar rates (27--35\% in R1, 24--30\% on the seesaw, 55--66\% on push), but the open-weight models regress more often (15--31\% \vs 3--15\% for the proprietary models). Qwen3.5-9B on the seesaw loses more right answers than it gains, so its accuracy falls with more trials.

\subsection{Tool Manipulation Rollouts and Analysis}
\label{sec:supp_tools}
\begin{figure*}[p]
\centering
{\small\textbf{(a) Hammer a nail.} Success: Argon, Opus. Fail: Sol, Qwen3.5-27B, Qwen3.5-9B.}\\[3pt]
\includegraphics[width=\textwidth]{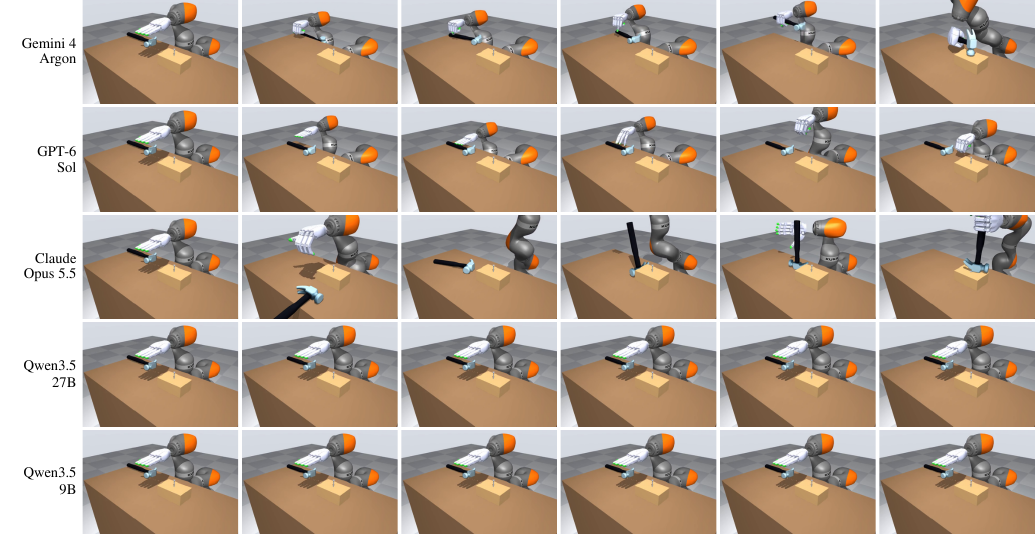}
\vspace{10pt}
{\small\textbf{(b) Wipe a spill.} Success: Argon. Fail: Sol, Opus, Qwen3.5-27B, Qwen3.5-9B.}\\[3pt]
\includegraphics[width=\textwidth]{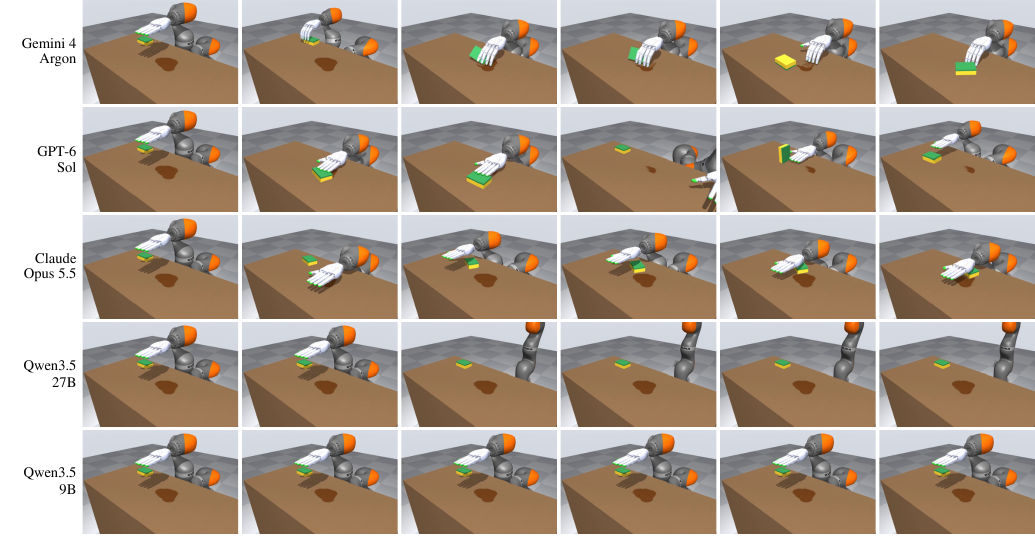}
\caption{\textbf{Sharpa hand, joint control.} Each line is one episode, from start (left) to end (right).}
\label{fig:supp_ro_sharpa}
\end{figure*}

\begin{figure*}[p]
\centering
{\small\textbf{(a) Pan to stove.} Success: Opus. Fail: Argon, Sol, Qwen3.5-27B, Qwen3.5-9B.}\\[3pt]
\includegraphics[width=\textwidth]{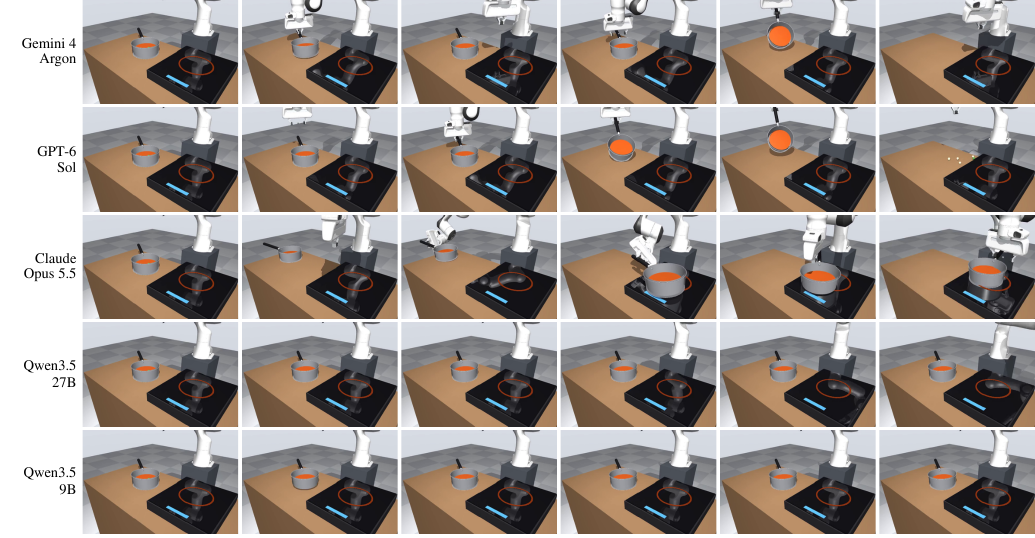}
\vspace{10pt}
{\small\textbf{(b) Stir a bowl.} Success: Sol, Opus. Fail: Argon, Qwen3.5-27B, Qwen3.5-9B.}\\[3pt]
\includegraphics[width=\textwidth]{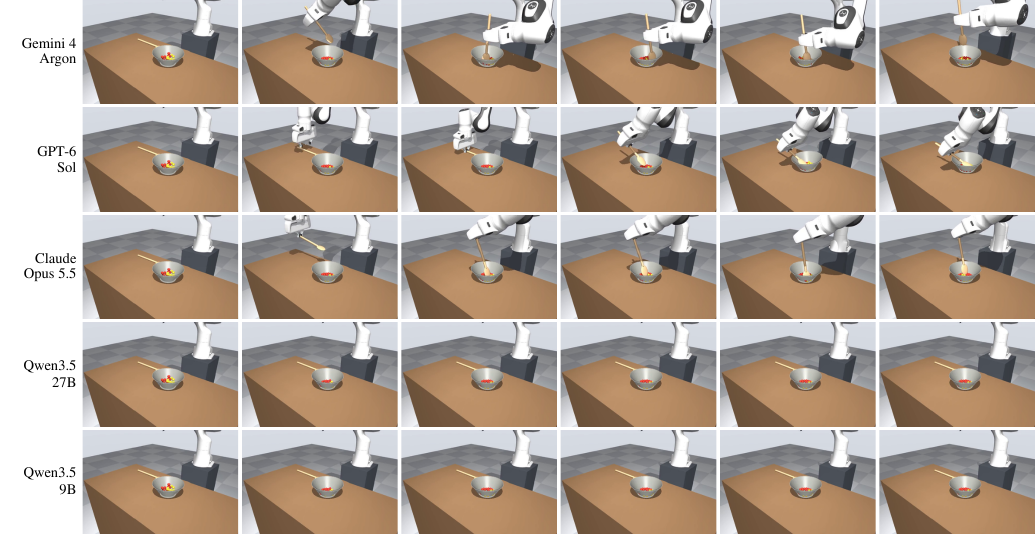}
\caption{\textbf{Franka, joint control.} Each line is one episode, from start (left) to end (right).}
\label{fig:supp_ro_franka}
\end{figure*}

\begin{figure*}[p]
\centering
{\small\textbf{(a) Stir a bowl.} Success: Argon, Sol, Opus, Qwen3.5-27B. Fail: Qwen3.5-9B.}\\[3pt]
\includegraphics[width=\textwidth]{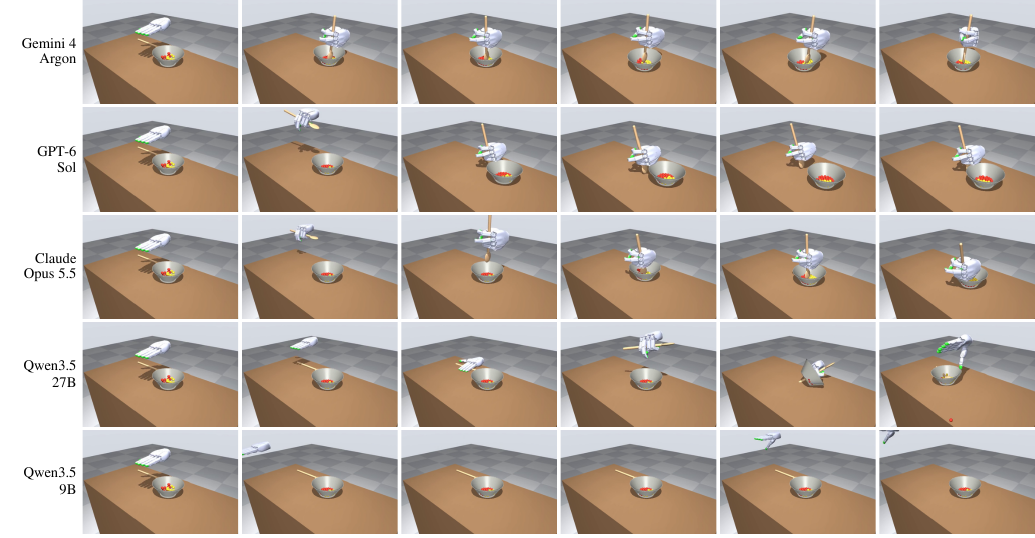}
\vspace{10pt}
{\small\textbf{(b) Tighten a screw.} Success: Argon, Opus. Fail: Sol, Qwen3.5-27B, Qwen3.5-9B.}\\[3pt]
\includegraphics[width=\textwidth]{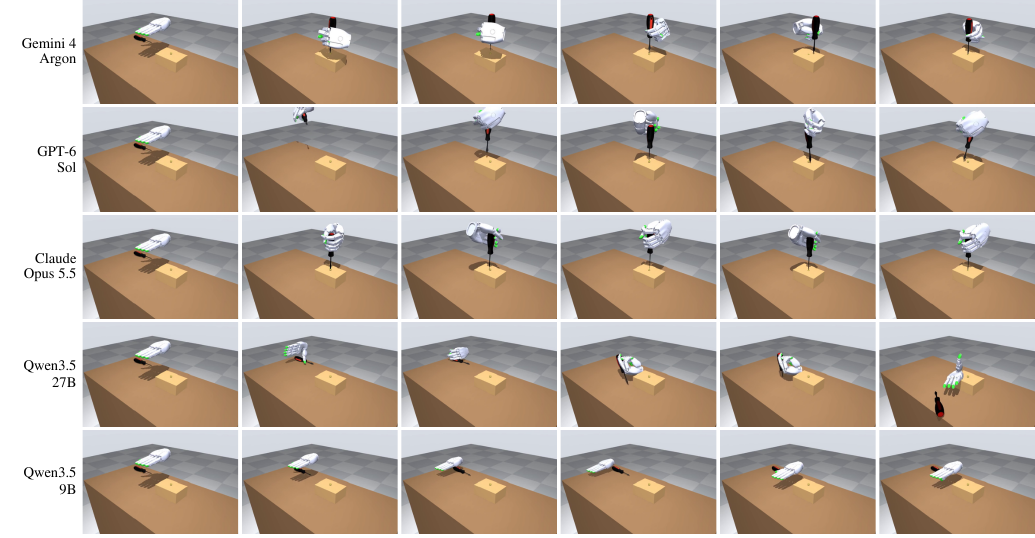}
\caption{\textbf{Sharpa hand, skills.} Each line is one episode, from start (left) to end (right).}
\label{fig:supp_ro_skills}
\end{figure*}

We provide the recorded qualitative rollouts of every model on two tasks per setup in \cref{fig:supp_ro_sharpa,fig:supp_ro_franka,fig:supp_ro_skills}, one page each, at the end of this supplement.
\clearpage

\clearpage

\end{document}